%% file: Thesis.tex
\documentclass[10pt,twoside]{book}                  %Official DTU-IMM Thesis document setup
\def\thesisversion{net}
\usepackage{LukeThesis}                             %Import Thesis base style
\usepackage{pdfpages}

\usepackage{listings}
\usepackage{color}
\usepackage{titlesec}
\usepackage{titling}
\usepackage[framed, numbered]{matlab-prettifier}
\usepackage{changepage}
\usepackage{enumitem}
\usepackage{tocloft}
\usepackage{setspace}
\usepackage{multirow}
\usepackage{titling}
\usepackage{float}
\usepackage{comment}
\usepackage{booktabs}
\usepackage{indentfirst}
\usepackage{lscape}
\usepackage[flushleft]{threeparttable}
\usepackage[english]{nomencl}
\usepackage{xcolor}
\usepackage{lipsum}
\usepackage{pbox}
\usepackage{tabularx}
\usepackage{graphicx}
\usepackage{xcolor}
\usepackage{arydshln}

\usepackage{amssymb}
\usepackage{numprint}
\usepackage{siunitx}
\usepackage{multicol}
\usepackage{subfig}
\usepackage{wrapfig}
\usepackage{adjustbox}
\usepackage{accents}
\usepackage{stfloats}
\usepackage[linesnumbered,ruled]{algorithm2e}
\usepackage{mathtools}

\definecolor{thalamus}{HTML}{67cc5c} % Medium Sea Green
\definecolor{cavum}{HTML}{cde01d} % Inch Worm
\definecolor{fossa}{HTML}{97d83e} % Yellow Green
\definecolor{head}{HTML}{fde724} % Saffron

\hypersetup{
    linkcolor=blue,
    citecolor=blue,
    urlcolor=blue
}
\def\thesisauthor{Paraskevas Pegios}                     %Author
\def\thesistitle{Towards Explainable and Generative AI for Fetal Ultrasound Image Analysis}               %Title
\def\thesishandin{30-September}                       %Submission date (Day-Month}
\def\thesisdegree{PhD}                              %Degree ('B.Eng', 'B.Sc.', 'M.Sc.' or 'PhD')
\def\thesisyear{2025}                               %Submission year
\def\thesisnumber{????}                             %DTU-IMM Serial number (do not include year)
\def\thesiskeywords{Keywords are, comma separated}  %PDF keywords
\derivethesisprops                                  %Derive dependent properties
\begin{document}
%------------------------
%Pre-frontmatter material
%------------------------
\prefrontmatter
%--------------------
%Frontmatter material
%--------------------
\frontmatter
\pagenumbering{roman}                               %Set frontmatter numbering style

\input{chapters/SummaryUK}                                   %English summary of Thesis
\markboth{}{}                                       %Set headings (left)(right)
\input{chapters/SummaryDK}                                   %Danish summary of Thesis
\markboth{}{}                                       %Set headings (left)(right)
\input{chapters/Preface}                                     %Preface
\markboth{}{}                                       %Set headings (left)(right)
\input{chapters/Acknowledgements}                            %Acknowledgements
\markboth{}{}                                       %Set headings (left)(right)
\input{chapters/Puplications}                            %Publications
\markboth{}{}                                       %Set headings (left)(right)
%------------------
% Table of contents
%------------------
\newpage\mbox{}\newpage
\chaptermark{Contents}
\pdfbookmark{\contentsname}{toc}
\renewcommand{\sectionmark}[1]{\markright{#1}}
\sectionmark{Contents}
\addtolength{\parskip}{-\baselineskip}

\tableofcontents
\addtolength{\parskip}{\baselineskip}
\renewcommand{\sectionmark}[1]{\markright{\thesection\ #1}}
%-------------
% Main content
%-------------
\mainmatter
\include{chapters/Introduction}                             
\include{chapters/Background}                                
\include{chapters/ContributionA}

\include{chapters/ContributionB}

\include{chapters/ContributionC}                                 
\include{chapters/Conlusion}                             
%-----------
% Backmatter
%-----------
\backmatter
\chaptermark{Bibliography}
\renewcommand{\sectionmark}[1]{\markright{#1}}
\sectionmark{Bibliography}
\addcontentsline{toc}{chapter}{Bibliography}        %Force addition of Bibliography to TOC
\bibliographystyle{ieeetr}                           %Use alpha codes for references
\bibliography{References}                           %Bibliography file called
\end{document}

%% file: chapters/SummaryUK.tex
\chapter{Abstract}

Artificial intelligence (AI) has transformed medical imaging and is becoming the standard for fetal ultrasound image preprocessing and analysis. However, responsible clinical deployment remains challenging due to concerns about transparency, bias, and robustness. This thesis adopts a human-centered perspective on explainable AI as a practical toolkit that can help people understand the strengths and limitations of AI models and datasets, supporting the responsible deployment of robust and fair AI systems. Motivated by the power of counterfactual explanations that explore realistic ``what-if'' scenarios and bridge explainable and generative AI, we focus on developing novel methods for counterfactual generation that serve both model-centric and data-centric analysis to understand model decisions and reveal biases in the data. Building on this perspective, we leverage modern generative diffusion models to build practical tools for unsupervised fetal brain anomaly detection and counterfactual generation in fetal image quality assessment, enabling downstream applications such as diagnosis of rare fetal brain cases and personalised training for novice sonographers. In addition, we advance the state-of-the-art in predicting spontaneous preterm deliveries from transvaginal ultrasound while enhancing explainability through actionable, clinician-oriented AI feedback. We hope our contributions outline a practical path toward establishing explainable and generative AI in fetal ultrasound image analysis and prenatal care.

%% file: chapters/SummaryDK.tex
\chapter{Abstract (Danish)}
\begin{otherlanguage}{danish}

Kunstig intelligens (AI) har forandret medicinsk billeddannelse og er ved at blive standarden for forbehandling og analyse af ultralydsbilleder af fostre. Ansvarlig klinisk implementering er dog fortsat udfordrende på grund af bekymringer om transparens, bias og robusthed. Denne afhandling anlægger et menneskecentreret syn på forklarlig AI som en praktisk værktøjskasse, der kan hjælpe mennesker med at forstå styrker og begrænsninger ved AI-modeller og datasæt og dermed understøtte ansvarlig udrulning af robuste og retfærdige AI-systemer. Motiveret af kraften i modfaktuelle forklaringer, der udforsker realistiske ``what-if''-scenarier og bygger bro mellem forklarlig og generativ AI, fokuserer vi på at udvikle nye metoder til ``counterfactual'' generering, der tjener både model-centrisk og data-centrisk analyse for at forstå modelbeslutninger og afsløre bias i data. Med dette perspektiv udnytter vi moderne generative diffusionsmodeller til at bygge praktiske værktøjer til usuperviseret detektion af fostrets hjernemisdannelser og til ``counterfactual'' generering i vurdering af billedkvalitet, hvilket muliggør downstream-anvendelser som diagnostik af sjældne hjernesager og personlig træning for nye sonografer. Derudover bringer vi forudsigelsen af spontan for tidlig fødsel fra transvaginal ultralyd op på et førende niveau, samtidig med at vi øger forklarligheden gennem handlingsrettet, klinikerorienteret AI-feedback. Vi håber, at vores bidrag skitserer en praktisk vej mod at etablere forklarlig og generativ AI i analyse af ultralydsbilleder af fostre og i prænatal omsorg.

\end{otherlanguage}

%% file: chapters/Preface.tex
\chapter{Approval}

This thesis was prepared at the Department of Applied Mathematics and Computer Science at the Technical University of Denmark in fulfillment of the requirements for acquiring a Doctor of Philosophy (Ph.D.) in Engineering.

%==================================================================================================
% SIGNATURE AREA
%==================================================================================================
\vspace{20mm}
\begin{center}
    \hspace{20mm} Lyngby, \thesishandin-\thesisyear
    \vspace{5mm}
    \newline
  %Update signature image file in line below
    \includegraphics[scale=0.5]{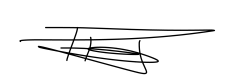}
\end{center}
\begin{flushright}
    \thesisauthor
\end{flushright}
% % % EOF % % %

%% file: chapters/Acknowledgements.tex
\chapter{Acknowledgements}

I am deeply grateful for the true love and support of my mother, Maria, my father, Kostas, my sister, Eirini, and my partner, Dorothea. 

Although Eirini and I had to leave Greece, and my family and friends are now spread across Europe, I always feel that they are by my side. I thank my parents for believing in me and encouraging me to follow my dreams. Without you, I would not be the person I am today. Eirini, thanks for inspiring me to pursue research and always being there with support and advice!

I am forever grateful to Dorothea for being by my side, celebrating the happy moments, and helping me through the difficult ones. Thank you for smiling through countless of my ``counterfactuals''. Without your love, patience, and encouragement throughout the three years of my PhD, this thesis would not have been completed. Thank you for everything!

To my dear friends from Greece -- Archontis, Nikiforos, Thanos, Michalis, Teo, Dafi, and Valadis -- thank you for making it feel as if no time has passed whenever we have the chance to meet.

I would like to thank fellow PhD students, postdocs, professors, and staff at DTU Compute. I am especially grateful to my office mates and friends, Thanos and Eike, for listening to my concerns and keeping me company during late evenings in the office – and to Eike for mentoring me at the start of my PhD. I am also thankful to fellow PhD students from Aasa’s and the SONAI group – Manxi, Chun Kit, Kamil, Andreas, Jakob, Emilie, and Nina – for our collaborations and for sharing ideas and experiences, as well as to all my co-authors with whom I have collaborated. Parts of the research in this thesis were only possible with your help, input, or encouragement. I was also lucky to supervise the incredibly talented bachelor’s and master’s students, Christian and Markus: the ideas we worked together significantly shaped my research interests and direction.

I have also been lucky to meet so many people at DTU Compute – Oscar, Changlu, Marco S., Minh, Onur, William, Marco P., Pawel, Dim, and Rami – thank you for all the discussions, the laughs during office hours or workshops, and the company during my late lunches. Of course, I would like to thank Giorgos for always welcoming me when I knocked on his office door, listening to my ideas, and sharing his own – leading to a rewarding collaboration and friendship – and Siavash for working together and giving me valuable feedback. I am also grateful to Enjer and Poul from DTU Compute’s IT support – always helpful, from printing posters to answering my naive requests -- and to the cleaning staff for heroically tackling my messy desk.

I also had the pleasure and honour of spending three months with the VIOS group at the University of Edinburgh and the CHAI Hub. Sotos Tsaftaris, thank you for hosting me during my research stay. I felt welcome from day one and learned a lot. I had the fortune to meet and collaborate with great people. Panos and Nikos, I am glad that we met and worked together! Ilias, Damian, Kurt, Analia, Konstantinos, Yuning, and Jun – thank you for making me feel so welcome. I really enjoyed my time in Edinburgh!

Last but not least, I would like to thank my supervisor, Aasa Feragen. I was fortunate to take her first course at DTU during my master’s, which set my focus on medical imaging, and her special courses helped crystallize the questions that later shaped my research directions. After completing my master’s thesis with Aasa, I worked as her research assistant while seeking PhD funding. I am grateful that she secured support from the Pioneer Centre for AI, and that I was awarded the PhD position funded by this grant. I am grateful to Aasa for giving me the opportunity to grow as a researcher and to make long-held goals a reality. I would also like to thank Morten Bo Søndergaard Svendsen, who was very helpful in shaping my PhD research direction and consistently encouraging, as well as my co-supervisors, Martin Tolsgaard and Anders Nymark Christensen. I am sincerely grateful to the Pioneer Centre for AI for providing an excellent environment to do research and for making this thesis possible (DNRF grant no. P1).

Finally, thanks to Grammarly and ChatGPT for fixing typos, correcting my spelling and grammar, and occasionally polishing my wording.

Thank you all!

%% file: chapters/Puplications.tex
\chapter{List of Publications}

The doctoral thesis is based on the following 6 publications:

\begin{enumerate}

    \item Nina Weng*, \underline{Paraskevas Pegios}*, Eike Petersen, Aasa Feragen, and Siavash Bigdeli; \textbf{``Fast Diffusion-Based Counterfactuals for Shortcut Removal and Generation''}, in European Conference on Computer Vision (\texttt{ECCV}), 2024, (\textbf{ECCV 2024 Oral}, \textbf{Top 2.3\%}), \\ (\underline{*shared first authorship -- equal contribution})~\cite{weng2024fast} 

    \item \underline{Paraskevas Pegios}, Emilie Pi Fogtmann Sejer, Manxi Lin, Zahra Bashir, Morten Bo Søndergaard Svendsen, Mads Nielsen, Eike Petersen, Anders Nymark Christensen, Martin Tolsgaard, and Aasa Feragen; \textbf{``Leveraging Shape and Spatial Information for Spontaneous Preterm Birth Prediction''},  in International Workshop on Advances in Simplifying Medical Ultrasound (\texttt{ASMUS}), \texttt{MICCAI} Workshop, 2023, (\textbf{Best Paper Honorable Mention Award})~\cite{pegios2023leveraging}

    \item Markus Ditlev Sjøgren Olsen, Jakob Ambsdorf, Manxi Lin, Caroline Taksøe Vester, Morten Bo Søndergaard Svendsen, Anders Nymark Christensen, Mads Nielsen, Martin Tolsgaard, Aasa Feragen, and\\ \underline{Paraskevas Pegios}; \textbf{``Unsupervised Detection of Fetal Brain Anomalies using Denoising Diffusion Models''}, in International Workshop on Advances in Simplifying Medical Ultrasound (\texttt{ASMUS}), \texttt{MICCAI} Workshop, 2024, (\textbf{Best Poster Award})~\cite{olsen2024unsupervised}
   
    \item \underline{Paraskevas Pegios}, Manxi Lin, Nina Weng, Morten Bo Søndergaard Svendsen, Zahra Bashir, Siavash Bigdeli, Anders Nymark Christensen, Martin Tolsgaard, and Aasa Feragen;  \textbf{``Diffusion-based Iterative Counterfactual Explanations for Fetal Ultrasound Image Quality Assessment''}, in International Workshop on Advances in Simplifying Medical Ultrasound (\texttt{ASMUS}), \texttt{MICCAI} Workshop, 2025~\cite{pegios2024diffusion}

    \item \underline{Paraskevas Pegios}, Aasa Feragen, Andreas Abildtrup Hansen, and Georgios Arvanitidis; \textbf{``Counterfactual Explanations via Riemannian Latent Space Traversal''}, accepted in \texttt{NeurIPS} Workshop on Symmetry and Geometry in Neural Representations (\texttt{NeurReps\textbf}), \texttt{NeurIPS} Workshop, 2024~\cite{pegios2024counterfactual}
    
    \item Emilie Pi Fogtmann Sejer, \underline{Paraskevas Pegios}, Manxi Lin, Zarha Bashir, C.B. Wulffa, Anders Nymark Christensen, Mads Nielsen, Aaasa Feragen, and Martin  Tolsgaard; \textbf{``The Combined Use of Cervical Ultrasound and Deep Learning Improves the Detection of Patients at Risk for Spontaneous Preterm Delivery''}, in American Journal of Obstetrics and Gynecology (\texttt{AJOG}), 2025~\cite{sejer2025combined}
\end{enumerate}

The 3-year research period leading to this doctoral thesis resulted in 6 more collaborative publications, which are not part of this thesis, but are listed below:

\begin{enumerate}

    \item Andreas Abildtrup Hansen, \underline{Paraskevas Pegios}, Anna Calissano, and Aasa Feragen; \textbf{``Graph Counterfactual Explainable AI via Latent Space Traversal''}, in Northern Lights Deep Learning (\texttt{NLDL}), 2025~\cite{hansen2025graph}

     \item Panagiotis Dimitrakopoulos, \underline{Paraskevas Pegios}, Steven McDonagh, and Sotirios A. Tsaftaris; \textbf{``When Pigs Fly: Evaluating Semantic Overconfidence in Deep Neural Network Classifiers''}, in International Conference on Image Processing (\texttt{ICIP}) Workshops, 2025~\cite{dimitrakopoulos2025pigs}

    \item Joris Fournel, \underline{Paraskevas Pegios}, Emilie Pi Fogtmann Sejer and Martin  Tolsgaard, Aasa Feragen; \textbf{``The Cervix in Context: Bias Assessment in Preterm Birth Prediction''}, in \texttt{MICCAI} Workshop on Fairness of AI in Medical Imaging (\texttt{FAIMI}), \texttt{MICCAI} Workshop, 2025~\cite{fournel2025cervix}

    \item Steffen Czolbe, \underline{Paraskevas Pegios}, Oswin Krause, and Aasa Feragen;  \textbf{``Semantic similarity metrics for image registration''}, in Medical Image Analysis (\texttt{MedIA}), vol. 87, 2023~\cite{czolbe2023semantic}

    \item Manxi Lin, Jakob Ambsdorf, Emilie Pi Fogtmann Sejer, Zahra Bashir, Chun Kit Wong, \underline{Paraskevas Pegios}, Alberto Raheli, Morten Bo Søndergaard Svendsen, Mads Nielsen, Martin Grønnebæk Tolsgaard, Anders Nymark Christensen, and Aasa Feragen; \textbf{``Learning semantic image quality for fetal ultrasound from noisy ranking annotation''}, in IEEE International Symposium on Biomedical Imaging (\texttt{ISBI}), 2024~\cite{lin2024learning}

    \item Nikos Spyrou, Athanasios Vlontzos, \underline{Paraskevas Pegios}, Thomas Melistas, Nefeli Gkouti, Yannis Panagakis, Giorgos Papanastasiou, and Sotirios A. Tsaftaris; \textbf{``Causally Steered Diffusion for Automated Video Counterfactual Generation''}, Preprint, 2025~\cite{spyrou2025causally}
    
\end{enumerate}

%% file: chapters/Introduction.tex
\chapter{Introduction}

\section{Motivation}

Artificial intelligence (AI) and deep learning~\cite{lecun2015deep} have revolutionized medical image analysis, rapidly advancing the state-of-the-art and achieving expert-level performance~\cite{de2018clinically,esteva2017dermatologist}. What began as benchmark success is now entering clinical practice, where models influence real decisions~\cite{mckinney2020international}. With this shift comes new obligations: the European Union AI Act~\cite{EUAIAct2024} classifies many clinical systems as high-risk and calls for transparency and human oversight, which renews the ethical question of accountability: ``who is responsible if things go wrong?''~\cite{wachter2017right}. As deployment expands and regulatory expectations rise, performance alone is not enough. We also need to understand how and why predictions are made, and when to trust them. Recent guidelines call for responsible and deployable AI in healthcare according to six principles: fairness, universality, traceability, usability, robustness, and explainability~\cite{lekadir2025future}. Within this framework, explainable AI (XAI) can provide methods and tools that help people understand models, outputs, and datasets, as well as the strengths and limitations of AI systems to promote and support their responsible  deployment and fair use.

While XAI has attracted considerable attention in recent years, there remains no universal definition of the term~\cite{arya2021one,ehsan2024social}. Concepts such as explainability, interpretability, and transparency are often used inconsistently, with their meanings shifting depending on context or audience~\cite{liao2020questioning,ehsan2024social}. Moreover, considerable efforts have been algorithm-centered~\cite{ehsan2021expanding}, often leaving a gap between research and societal needs~\cite{arya2021one,vaughan2020human}. Rather than focusing solely on technocratic concerns, such as mere algorithmic design or benchmarking, a human-centered paradigm emphasizes the overarching \emph{``goal of making AI systems understandable to people''}~\cite{liao2021human}. We adopt this human-centered perspective, as real-world medical applications often require a broader understanding of an AI system’s behavior~\cite{chen2022explainable}, including explanations of individual decisions, information about model confidence~\cite{zhang2020effect} or performance characteristics~\cite{guidotti2018survey,dodge2019explaining}, and insights into the properties of the training data~\cite{liao2020questioning}, and operational costs~\cite{dhar2025beyond}.

Two broad strategies toward XAI are often distinguished~\cite{guidotti2018survey,lipton2018mythos}: building models that are inherently interpretable and using powerful black-box models that rely on post-hoc explanations. The former offers transparency by design, as the decisions can be directly understood from the model structure, parameters, or outputs~\cite{rudin2019stop}. The latter utilize complex deep learning models, which usually require post-hoc methods to make their predictions understandable. Interpretable models tend to work best when prior knowledge can be incorporated into the design and when training data are carefully curated and well-annotated~\cite{lin2024knowledge}. Still, black-box models remain prevalent in practice thanks to their reduced reliance on manual feature engineering and empirical performance, which has spurred a large body of post-hoc methods~\cite{arrieta2020explainable,rudin2019stop}.

A widely used taxonomy of \emph{post-hoc} methods~\cite{arya2021one,lipton2018mythos} distinguishes between global, which provide a high-level understanding of a model’s overall decision-making process, and local explanations, which focus on the decision process in a specific region and can take the form of outcome explanations or counterfactual inspections of individual predictions~\cite{guidotti2018survey}. Individual \emph{outcome explanations} account for a particular decision, whereas \emph{counterfactual inspections} explore a ``what if'' scenario by examining how changes to the input would alter the prediction~\cite{guidotti2018survey}. Local methods 
generate explanations for a given query and can also be divided into feature-based approaches, such as \emph{saliency maps} that highlight where the model focuses on the input~\cite{springenberg2014striving,selvaraju2017grad}, and \emph{example-based} approaches, which explain predictions through representative cases~\cite{kim2016examples,gurumoorthy2019efficient,silva2020interpretability}.

\begin{figure}[t]
	\centering
	{\includegraphics[scale =0.50]{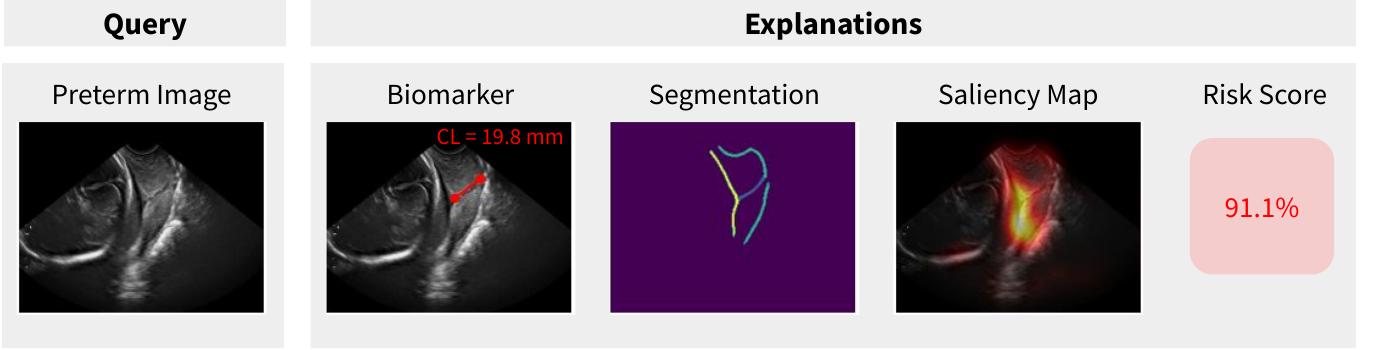}}
	\caption{\emph{Different types of explanations for spontaneous preterm birth prediction.} The query is a transvaginal ultrasound image from a case of preterm birth. Cervical length (CL), the clinical biomarker, can be measured from an expert-defined segmentation mask. For black-box models, post-hoc saliency methods~\cite{springenberg2014striving,selvaraju2017grad} can highlight the regions of the image most relevant for the prediction, while a well-calibrated confidence can be interpreted as a risk score. Figure adopted from~\cite{pegios2023leveraging} and~\cite{sejer2025combined}.}
\label{fig:xaibasic}
\end{figure}

\begin{figure}[t]
	\centering
	{\includegraphics[scale =0.50]{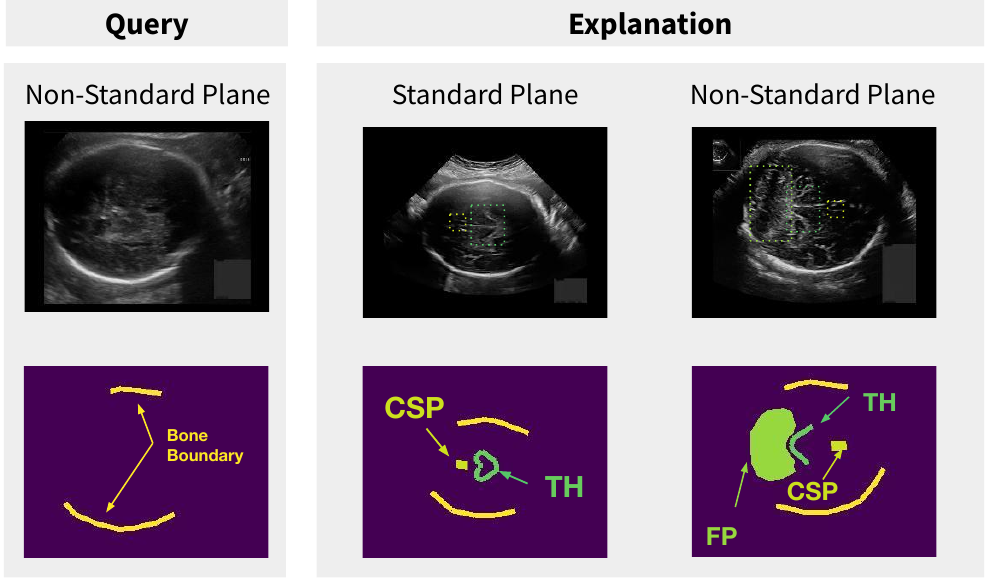}}
	\caption{\emph{Example-based explanations for fetal ultrasound quality assessment.} The query is a non-standard plane. As explanations, an example of a high-quality standard plane and one of a low-quality non-standard plane are provided. Standard planes are defined as particular anatomical planes through the fetus. A fetal head standard plane should show \textcolor{thalamus}{thalamus (TH)},  \textcolor{cavum}{cavum septi pellucidi (CSP)}, but \emph{not} \textcolor{fossa}{fossa posterior (FP)}. The bone boundaries should support the correct placement of calipers. Figure adopted from~\cite{pegios2024diffusion}.}
\label{fig:xaiexamples}
\end{figure}

Consider the task of predicting spontaneous preterm birth using transvaginal ultrasound, defined as delivery before 37 weeks of gestation, shown in Figure~\ref{fig:xaibasic}. In clinical practice, sonographers assess cervical length -- the length of the cervical canal -- which serves as the gold-standard clinical biomarker, with values below 25 mm used as an indicator of increased risk~\cite{coutinho2022isuog}. An interpretable AI system could mimic clinical practice by providing predictions based on cervical length, for instance, from expert-defined segmentation masks generated by a dedicated segmentation model~\cite{wlodarczyk2019estimation}. These masks can be provided as direct visual feedback to sonographers~\cite{dagle2022automated}, as segmentation masks have been proven very effective in medical imaging, not only for accurate diagnosis but also for helping humans in understanding visual concepts~\cite{sun2023explain,ghorbani2019towards,santamaria2020towards,lin2022saw}. Alternatively, the mask can be used to manually extract other clinically relevant handcrafted features~\cite{banos2018quantitative} and develop simpler, more interpretable machine learning models~\cite{rundo2024image}. In contrast, a more powerful black-box model can be developed to predict the outcome directly, with post-hoc, feature-based saliency maps~\cite{springenberg2014striving,selvaraju2017grad}, highlighting the image regions most relevant for the decision. The outcome explanation can further be accompanied by a calibrated risk score, offering an interpretable measure of the model’s confidence~\cite{zhang2020effect}. In Chapter~\ref{sec:chapterC}, we present an extensive evaluation of both clinical and machine learning baselines for preterm birth prediction on a large dataset, and a deep learning method that outperforms existing approaches while providing additional explainability, including different kinds of output explanations as illustrated in Figure~\ref{fig:xaibasic}.

Figure~\ref{fig:xaiexamples} illustrates an example-based explanation for fetal ultrasound quality assessment. Image quality is critical for downstream clinical tasks: if standard planes are imprecisely acquired or the target anatomy is not adequately visualized, subsequent measurements and clinical decisions can be wrong. Thus, international ultrasound societies define quality by whether specific anatomical structures are visible in the acquired image~\cite{coutinho2022isuog}. Given a standard plane classifier, the query image in Figure~\ref{fig:xaiexamples} should be predicted as non-standard because neither the thalamus nor the cavum septi pellucidi are visible. An example-based explanation can then contrast the query with representative cases from other patients, for instance, a gold-standard plane in which the relevant structures are clearly visible, alongside another non-standard plane, such as a posterior fossa view, to show how it departs from the target. In practice, such methods often rely on a notion of similarity to retrieve instances from the training data~~\cite{kim2016examples,gurumoorthy2019efficient}.

\begin{figure}[t]
	\centering
	{\includegraphics[scale =0.50]{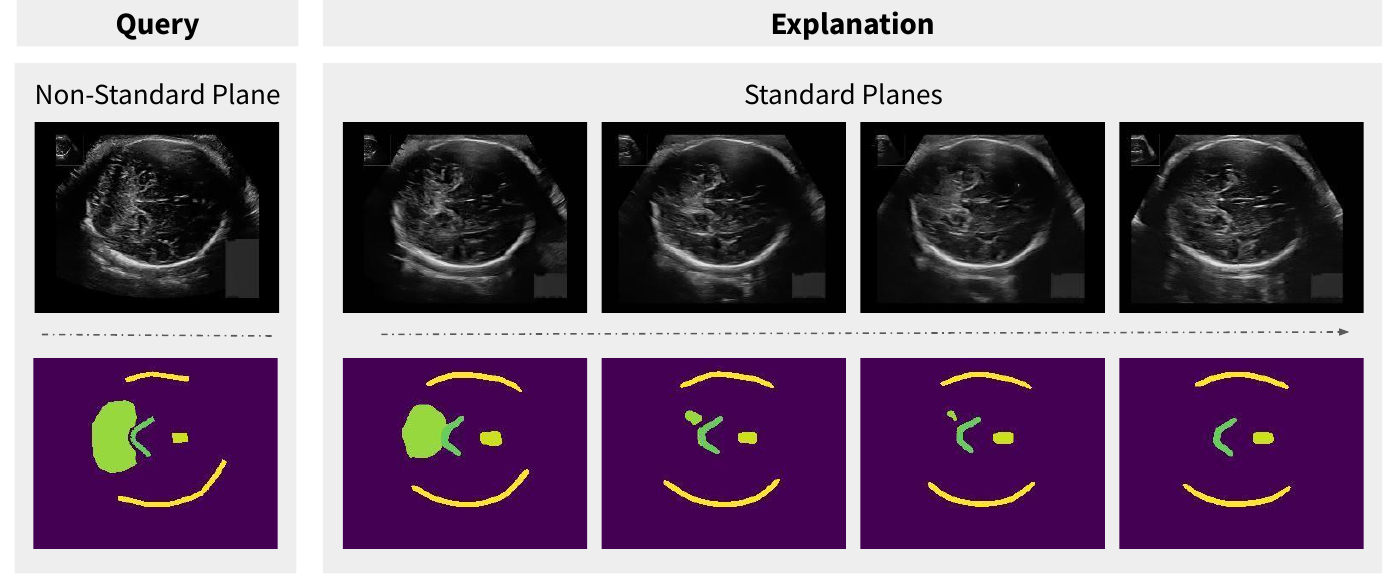}}
	\caption{\emph{Counterfactual explanation for fetal ultrasound quality assessment.} The query image is a low-quality standard plane. Explanation demonstrates the path toward a higher-quality standard plane. Figure adopted from~\cite{pegios2024diffusion}.}
\label{fig:xaicounter}
\end{figure}

\begin{figure}[t]
	\centering
	{\includegraphics[scale =0.50]{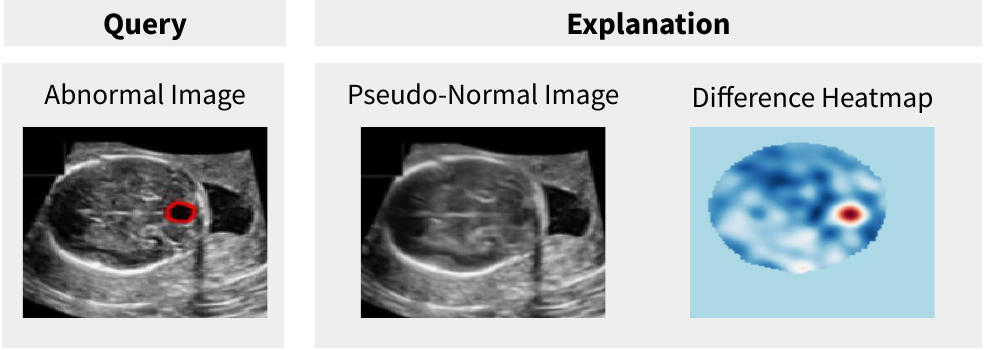}}
	\caption{\emph{Reconstruction-based approach for unsupervised anomaly detection}. The query is an image of an abnormal head. The explanation generates a pseudo-normal image along with a difference heatmap that localizes the abnormality. Figure adopted from~\cite{olsen2024unsupervised}.}
\label{fig:xaidiff}
\end{figure}

Outcome explanations, such as saliency maps or segmentation masks, only provide partial information, while example-based methods that retrieve samples from the training set to demonstrate specific concepts are not enough for exploring ``what-if'' scenarios. Figures~\ref{fig:xaidiff} and~\ref{fig:xaicounter} present counterfactual inspections in the context of fetal ultrasound analysis. Figure~\ref{fig:xaicounter} shows a \emph{counterfactual explanation} of a fetal head standard plane classifier, where a low-quality fetal head plane is progressively modified toward a higher-quality standard plane. In this case, the counterfactuals explain the classifier’s decision by showing how changes to the query can shift the prediction from non-standard to standard, providing an interpretable account of the decision boundary between the two classes~\cite{wachter2017counterfactual}. In Figure~\ref{fig:xaidiff}, the task is unsupervised fetal head anomaly detection, where a reconstruction-based approach can be used to define the prediction~\cite{fernando2021deep}. In practice, a generative model is trained only on normal fetal brain images, and when the query contains an anomaly, the model produces a \emph{pseudo-normal reconstruction}. By comparing them, abnormal regions can be highlighted in a heatmap, which reveals the features responsible for the decision. In Chapter~\ref{sec:chapterB}, we build on these ideas and demonstrate how modern generative AI~\cite{bond2021deep}, in particular diffusion models~\cite{yang2023diffusion}, can be leveraged to realize such applications.

\emph{But for whom are the explanations?} Human-centered XAI approaches~\cite{arya2021one,vaughan2020human,liao2021human} emphasize that explanations need to account for different stakeholders~\cite{miller2019explanation}, as people with and without technical backgrounds often interpret them in different ways~\cite{ehsan2024xai}. Explanations should therefore be tailored to the \emph{needs} of the intended audience~\cite{gerlings2021explainable}. For instance, in \emph{fetal ultrasound}, the questions asked can vary widely: \emph{developers} may ask ``which features drove this particular decision, or did the model learn the right signal?'', \emph{sonographers} may ask ``which anatomical structure triggered the high-risk flag'', \emph{fetal medicine consultants} may ask ``how confident is the model, and is it calibrated?'', \emph{students} may ask ``how should a high-quality standard plane look like here?'', and \emph{patients} may ask ``what does this mean for me, and what can I do next?''. Ignoring these differences risks rendering explanations ineffective, whereas well-designed explanations can inform users and build trust~\cite{kulesza2013too}. A detailed step-by-step explanation may help novices to learn important concepts but overwhelm a busy clinician, while a single biomarker or risk score may be sufficient for a consultant but feel impersonal to a patient, who might instead benefit more from a visual explanation that clarifies why the risk is high.

A recurring question in explainable AI is whether explanations should primarily focus on model decisions or instead highlight properties of the data~\cite{arya2021one}. At the ECCV 2024 workshop ``Explainable Computer Vision: Where are We and Where are We Going?''\footnote{\url{https://excv-workshop.github.io/2024/}}, Alexei A. Efros argued that \emph{``it’s all about the data''}, and \emph{``instead of explaining the algorithms, we need to understand the data''}, i.e., puzzling model behavior often reflects quirks of the training data rather than mysterious model mechanics. This idea suggests shifting attention from model-centric to data-centric explanations and aligns with a common deep learning failure pattern: \emph{shortcut learning}, where models exploit correlations and biases in the training data to predict the target label based on a spurious shortcut rather than genuinely discriminative features~\cite{geirhos2020shortcut}. For example, in chest X-ray disease classification, models may exploit support devices such as pacemakers or dataset-specific markers instead of pathology~\cite{degrave2021ai,jabbour2020deep}. In fetal ultrasound, standard plane classifiers may focus on embedded text and calipers rather than fetal anatomy~\cite{mikolaj2023removing}. Counterfactual explanations methods can be particularly powerful here, as they can be used to generate controlled, synthetic dataset variations with and without suspected shortcut features, and detect or quantify shortcut learning in downstream tasks, as we demonstrated in Chapter~\ref {sec:paperA2}.

\section{Approach}

\emph{Why focus on counterfactual explanations?} In this thesis, we chose to focus on generative counterfactual methods due to their unique ability to explain model decisions and expose data biases by answering what-if questions~\cite{wachter2017counterfactual}. Early user studies found that counterfactual explanations feel more intuitive than other example-based approaches~\cite{dodge2019explaining,binns2018s}. In computer vision, recent human-centered studies for visual explanations caution that standard heatmaps or saliency maps can inflate unwarranted trust~\cite{kim2022hive}, whereas interactive what-if exploration helps users focus and feel in control~\cite{panigrahi2025interactivity}. Moreover, counterfactuals have been proven more effective than other explanations in teaching humans to correctly differentiate between fine-grained classes~\cite{goyal2019counterfactual}, showing their potential to advance visual learning~\cite{chiquier2025teaching}.
Finally, they enable debugging and auditing and help in evaluating robustness and identifying failures at both the model and data levels~\cite{wachter2017counterfactual}. Taken together, these strengths make counterfactuals broadly useful for different stakeholders~\cite {gerlings2021explainable, dhar2025beyond}: they give developers concrete tools for model- and data-debugging, enable validators to assess fairness and robustness, provide operators with guidance for decision-making, offer affected users actionable suggestions, as well as provide learners with effective learning materials for visual learning~\cite{chiquier2025teaching}. Inspired by their potential to build user-centered tools in different settings, in Chapter~\ref{sec:chapterA}, we contribute novel methods for counterfactual explanations. 

\section{Scope}

While deep learning has become the standard for fetal ultrasound image processing and analysis~\cite{fiorentino2023review}, this thesis scopes a broad agenda towards establishing explainable~\cite{chen2022explainable} and generative AI~\cite{bond2021deep} to improve transparency and robustness. Motivated by the promise of counterfactual explanations~\cite{wachter2017counterfactual}, which bridge explainable and generative AI through realistic ``what if'' reasoning, this work focuses on building novel counterfactual generation methods that support both model-centric and data-centric analysis to understand model decisions and detect shortcuts in training data. Building on this perspective, the thesis leverages modern diffusion models~\cite{yang2023diffusion}, as generative priors in fetal ultrasound to build tools for unsupervised fetal brain anomaly detection and counterfactual generation in image-quality assessment, enabling downstream applications such as diagnosis of rare fetal brain cases and personalized clinical training. In addition, the thesis advances the state-of-the-art in the challenging task of spontaneous preterm birth prediction from cervical ultrasound, while enhancing explainability through actionable, clinician-oriented AI feedback.

\section{Contributions}

The main contributions of this thesis are organized into three parts, each comprising two papers: (A) methods for counterfactual explanations, (B) diffusion models for fetal ultrasound image analysis, and (C) enhancing explainability for high-risk pregnancies with a focus on spontaneous preterm birth prediction.

\label{sec:contributions}

\subsection*{Contribution A: Methods for Counterfactual Explanations}
\begin{enumerate}[label=A.\arabic*]
  \item \textbf{Counterfactual Explanations via Riemannian Latent Space Traversal}, in Proceedings of the 4th (2025) and 3rd (2024) \texttt{NeurIPS} Workshops on Symmetry and Geometry in Neural Representations, 2026~\cite{pegios2024counterfactual,pmlr-v282-pegios26a}

    We propose generating counterfactual explanations through Riemannian latent space traversal by introducing a Riemannian geometry in the latent space induced by a well-calibrated stochastic decoder. Our approach allows us to obtain robust counterfactual trajectories with high fidelity, as demonstrated by our experiments in real-world tabular datasets.
    
  \item \textbf{Fast Diffusion-Based Counterfactuals for Shortcut Removal and Generation}, in European Conference on Computer Vision (\texttt{ECCV}), 2024, (\textbf{ECCV 2024 Oral}, \textbf{Top 2.3\%})~\cite{weng2024fast} 

  We introduce an efficient diffusion-based method for region-constrained visual counterfactual explanations, with significant inference speed-up at comparable image quality to state-of-the-art. We further demonstrate how our method can be used for generating counterfactuals with and without suspected shortcuts across different medical imaging datasets and benchmarks, and introduce a pipeline to detect shortcut learning in practice.
\end{enumerate}

\subsection*{Contribution B: Diffusion Models for Fetal Ultrasound Image Analysis}
\begin{enumerate}[label=B.\arabic*]
  \item \textbf{Unsupervised Detection of Fetal Brain Anomalies using Denoising Diffusion Models}, in International Workshop on Advances in Simplifying Medical Ultrasound (\texttt{ASMUS}), \texttt{MICCAI} Workshop, 2024, (\textbf{Best Poster Award})~\cite{olsen2024unsupervised}

  We frame fetal brain anomaly detection as an unsupervised problem to address scarce abnormal data, using diffusion-based reconstruction. We provide the first study of different noise types for fetal ultrasound and a noise-agnostic, inpainting-based framework. Our approach matches supervised baselines in a challenging clinical dataset across common anomalies without assuming prior knowledge of specific anomaly types.
  \item \textbf{Diffusion-based Iterative Counterfactual Explanations for Fetal Ultrasound Image Quality Assessment}, in International Workshop on Advances in Simplifying Medical Ultrasound (\texttt{ASMUS}), \texttt{MICCAI} Workshop, 2025~\cite{pegios2024diffusion}

  We propose a diffusion-based iterative approach for counterfactual generation and demonstrate its effectiveness to generate realistic, high-quality standard planes from low-quality non-standard ones. While rooted in explainable AI, our approach has potential applications beyond model explainability by enabling impactful generative AI applications such as personalized clinical training and computer-assisted plane acquisition.
  
\end{enumerate}

\subsection*{Contribution C: Enhancing Model Explainability for High-Risk Pregnancies}
\begin{enumerate}[label=C.\arabic*]
  \item \textbf{Leveraging Shape and Spatial Information for Spontaneous Preterm Birth Prediction}, in International Workshop on Advances in Simplifying Medical Ultrasound (\texttt{ASMUS}), \texttt{MICCAI} Workshop, 2023, (\textbf{Best Paper Honorable Mention Award})~\cite{pegios2023leveraging}
  
   We evaluate clinican and machine learning baselines for predicting spontaneous preterm births from transvaginal ultrasound and introduce a deep learning method that leverages cervical shape and spatial information, outperforming prior approaches, and offering improved explainability.
  
  \item \textbf{The Combined Use of Cervical Ultrasound and Deep Learning Improves the Detection of Patients at Risk for Spontaneous Preterm Delivery}, in American Journal of Obstetrics and Gynecology (\texttt{AJOG})~\cite{sejer2025combined}
  
    We report the first large-scale multicenter analysis demonstrating that our model is more sensitive than the clinical standard in identifying high-risk pregnancies for spontaneous preterm birth across multiple patient characteristics, hospital sites, and ultrasound machines, with strong performance at earlier gestational ages, which allows for timely clinical interventions.
  
\end{enumerate}

\section{Data Approval}
The ultrasound datasets used in this thesis consist of images collected across Denmark, paired with patient information and pregnancy outcomes obtained from the Danish Fetal Medicine Database~\cite{ekelund2016danish}. Data extraction was conducted with permission from the Danish Health Authorities, and the presented studies were approved by the Danish Data Protection Agency (protocol no. P-2019-310) and the Danish Patient Safety Authority (protocol no. 3-3031-2915/1). 

\section{Outline}
In this Chapter, we introduced our motivation for explainable and generative AI in fetal ultrasound, presenting the scope and our main contributions. Chapter~\ref{sec:background} provides the necessary background: counterfactual explainable AI (concepts, generation, applications, evaluation) and tools built on diffusion models (unconditional generation, inpainting, guided diffusion, controllable generation).
Chapter~\ref{sec:chapterA} contains Contribution A, developing methods for counterfactual explanations: Riemannian latent-space traversal~\cite{pegios2024counterfactual} and fast diffusion-based counterfactuals for shortcut removal and generation~\cite{weng2024fast}. Chapter~\ref{sec:chapterB} contains Contribution B, leveraging diffusion models for fetal ultrasound: unsupervised fetal brain anomaly detection via diffusion reconstruction~\cite{olsen2024unsupervised} and iterative diffusion-based counterfactuals for image-quality assessment~\cite{pegios2024diffusion}. Chapter~\ref{sec:chapterC} contains Contribution C, enhancing explainability for high-risk pregnancies: a shape- and spatially-aware deep learning model for spontaneous preterm birth prediction~\cite{pegios2023leveraging} and a multicentre evaluation of our model~\cite{sejer2025combined}. Chapter~\ref{seC:remarks} offers final remarks, including discussion and conclusions. 

%% file: chapters/Background.tex
\chapter{Background}
\label{sec:background}

\section{Counterfactual Explainable AI}

A \emph{counterfactual} describes a hypothetical ``what-if'' scenario that differs from an actual event. The practice of counterfactual thinking dates back to ancient Greek philosophers Aristotle and Plato, who examined the nature and value of imagining unreal yet plausible alternatives~\cite{birke2011counterfactual}. Centuries later, the German polymath Leibniz further explored this idea, introducing the concept of ``closest possible worlds''~\cite{olson1995might}. During the last century, analytic philosophers such as Nelson Goodman and David Lewis provided analytical frameworks for counterfactual reasoning~\cite{lewis1973counterfactuals,nelson2018problem}. Empirical studies in psychology have since demonstrated that counterfactual thinking enhances human reasoning, promotes adaptive behavior, and deepens understanding and critical thinking~\cite{fillenbaum1974information,kahneman1986norm}.
More recently, drawing on this rich history, Judea Pearl developed and established a computational framework for probabilistic and counterfactual reasoning that inspired many contemporary research directions in computer science~\cite{pearl2014probabilistic}.

In the modern area of machine learning and XAI, the need for transparency and fairness in automated systems from the legal community has given rise to counterfactual explainability~\cite{wachter2017right,malgieri2017right}. In this context, counterfactuals serve as \emph{explanations} by employing ``what-if'' scenarios to demonstrate how small changes to inputs would change model outputs, moving beyond mere debugging~\cite{bastani2017interpretability} or feature importance~\cite{ribeiro2016should} to empower users to take action. Wachter et al.~\cite{wachter2017counterfactual} proposed them as a general post-hoc XAI method to reveal the reasons behind a model decision and uncover potential inaccuracies and biases in the data.  
Recent advances in deep generative modeling~\cite{bond2021deep,yang2023diffusion} have significantly pushed the state-of-the-art forward, unlocking scalable, realistic counterfactuals across different data modalities~\cite{stepin2021survey,guidotti2024counterfactual,prado2024survey}. Today, counterfactual XAI is recognized as a well-established research field~\cite{verma2024counterfactual}.

In this Chapter, we present the background for counterfactual XAI. Chapter~\ref{sec:desiterata} introduces the definition and key desiderata of counterfactual explanations. Chapter~\ref{sec:generating} discusses the adopted methodology for counterfactual generation. Chapter~\ref{sec:applications} reviews different applications, while Chapter~\ref{sec:evaluations} discusses evaluation metrics for counterfactual explanation methods.

\subsection{Counterfactual Explanations}
\label{sec:desiterata}

A counterfactual explanation (CE) addresses the question: 
\begin{quote}
  ``What is the minimal \emph{realistic} change to the input that would alter the model’s prediction to a specified alternative outcome?''
\end{quote}

\begin{figure}[t]
	\centering
	{\includegraphics[scale =0.42]{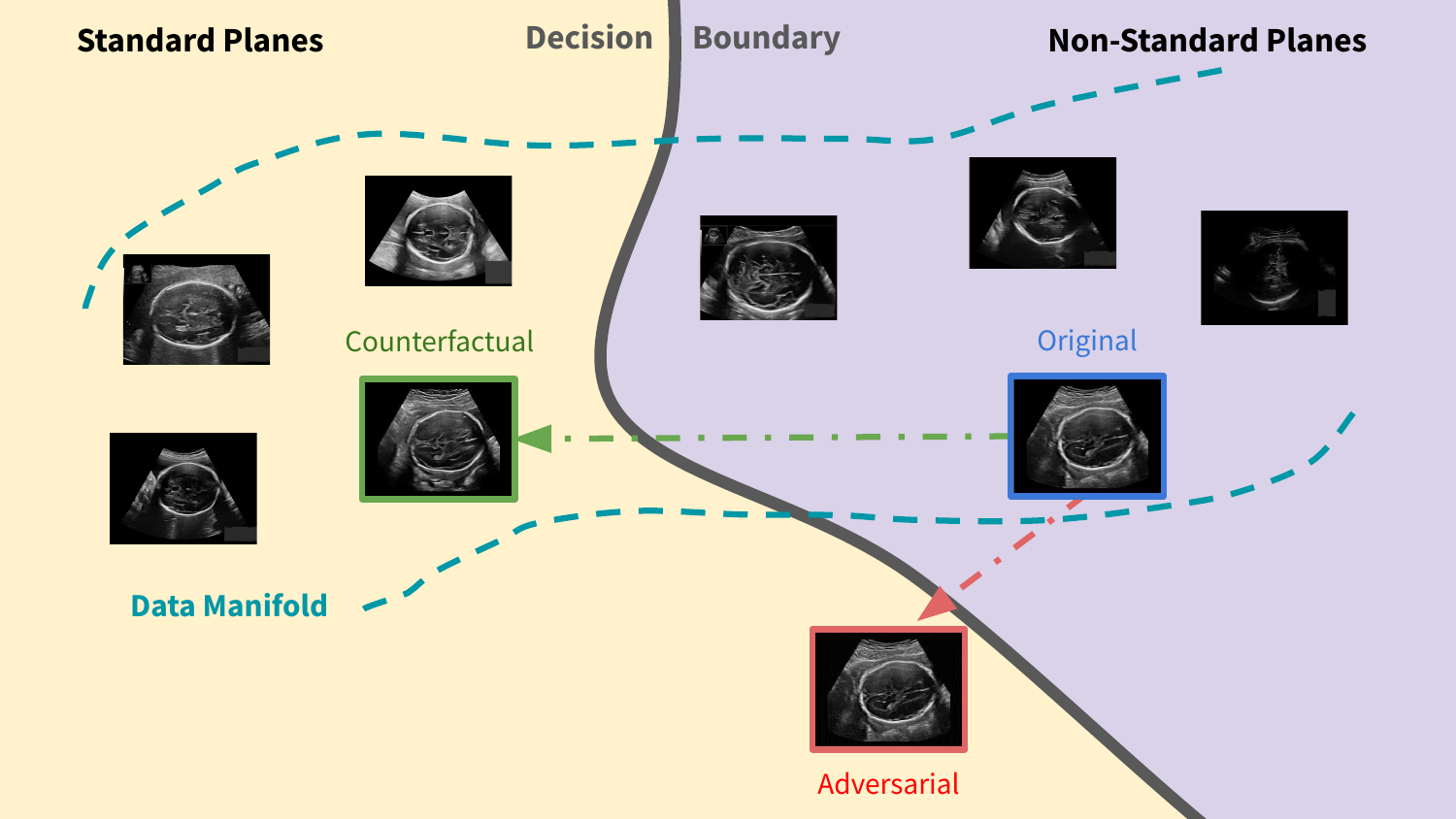}}
	\caption{Two possible paths (red and green) from a low-quality non-standard plane (original, blue) to cross the decision boundary. The red path, while shortest, falls off the data manifold, resulting in an adversarial example, whereas the green path stays on the manifold and results in a realistic counterfactual.}
\label{fig:decicionboundary}
\end{figure}

Although one could, in principle, use adversarial attacks~\cite{goodfellow2014explaining,moosavi2016deepfool} to alter a prediction, these two concepts differ fundamentally. Adversarial examples rely on imperceptible perturbations to mislead a classification model. In contrast, counterfactual explanations seek semantically coherent modifications to the input that yield plausible, human‐interpretable examples. Although both approaches can help users understand the decision boundary of a classifier, counterfactuals are confined to the data manifold. Figure~\ref{fig:decicionboundary} illustrates the decision boundary of a fetal head standard plane classifier and compares the two concepts. 

In this sense, a useful CE should satisfy the following key desiderata: 

\begin{itemize}
    \item \textbf{Validity:} The CE must change the prediction of the model to the desired outcome. Otherwise, it does not provide useful information~\cite{wachter2017counterfactual}.

    \item \textbf{Realism:} The CE must be consistent with human expectations to be trustworthy~\cite{thagard1989explanatory}. In other words, it must resemble an instance from the training dataset and preserve observed correlations among input features.
    
    \item \textbf{Closeness:} The modification should reflect the ``closest possible world'' to the input~\cite{wachter2017counterfactual}. 
    The CE should follow an optimal path from the original to the target class, preserving key identity characteristics of the input.     
\end{itemize}

\begin{figure}[t]
	\centering
	{\includegraphics[scale =0.52]{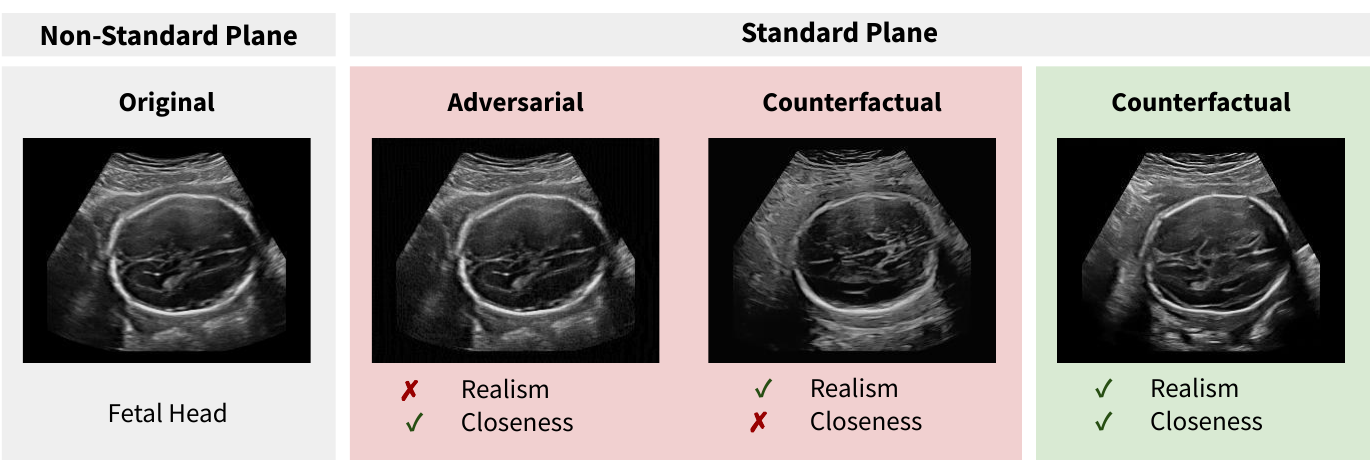}}
	\caption{Counterfactual criteria: A valid counterfactual should be both realistic and close to the original input. The original image is a low-quality, non-standard head plane. The adversarial example flips the prediction of the target classifier by adding adversarial noise, and the middle counterfactual is a plausible standard plane but completely different from the input. The rightmost counterfactual improves quality while satisfying realism and closeness.
    }
\label{fig:realsimcloseness}
\end{figure}

Typically, explanations should remain simple, as small changes are easier to understand~\cite{thagard1989explanatory}. Closeness often targets minimal changes, and it is framed as proximity and sparsity~\cite{verma2024counterfactual}, or as region constraints for highly localized edits in images~\cite{jeanneret2023adversarial}.  However, in fetal ultrasound, improving a non-standard plane to a higher quality standard plane, in reality, requires reorienting the acquisition to the recommended axial planes through careful probe movements~\cite{salomon2019isuog}. Thus, in this context, a counterfactual should change large parts of the input image but preserve the identity of the fetus presented in the original image. In that respect, we argue that closeness should be an application-dependent notion.

Consider the example in Figure~\ref{fig:realsimcloseness} in the context of fetal head ultrasound quality assessment, where quality is defined by the visibility of specific brain structures as described in Figure~\ref{fig:xaiexamples}. The original image is a low-quality, non-standard head plane in which neither the thalamus nor the cavum septi pellucidi is clearly visible. In the adversarial panel, the label is flipped with imperceptible perturbations, i.e., the quality in practice is unchanged, and the result looks very similar to the input, not reflecting a realistic standard plane. The middle counterfactual illustrates a plausible high-quality standard plane of a fetal head. Still, it departs substantially from the original input -- the anatomy appears mirrored and the fetus's identity changed -- offering limited insight into the model’s behavior. The rightmost counterfactual reveals the required brain structures while staying close to the input, thus satisfying both realism and closeness. 

Other criteria, such as diversity~\cite{wachter2017counterfactual}, actionability~\cite{ustun2019actionable}, and causality~\cite{pearl2009causality}, may also be required depending on the application. For instance, diversity becomes important when providing multiple counterfactuals, as it allows users to explore different paths to the desired outcome~\cite{dandl2020multi,mothilal2020explaining,rodriguez2021beyond,jeanneret2022diffusion}. In many applications for algorithmic fairness~\cite{kleinberg2018algorithmic}, such as algorithmic recourse~\cite{karimi2021algorithmic}, a counterfactual explanation must be actionable by changing only features a user can pragmatically modify, while a person's identity features, e.g, nationality, must remain untouched~\cite{ustun2019actionable,joshi2019towards,poyiadzi2020face}.  Finally, in similar applications, causality requires that counterfactual changes respect known causal relationships between features in the dataset, assuming such prior knowledge is available~\cite{goyal2019explaining,karimi2020Balgorithmic,pawlowski2020deep,sanchez2022diffusion}.

Counterfactual explainability and causality draw on similar inspirations and may pursue overlapping goals~\cite{woodward2005making,melistas2024benchmarking} as counterfactual generation can be viewed through the lens of causal inference~\cite{pearl2016causal}. However, there are important differences in how they are typically used and interpreted in practice~\cite{shmueli2025ifs}. In causal inference, the focus is on estimating causal effects of interventions in the data generation process, whereas in counterfactual explainable AI, counterfactuals are used to understand the predictions of a specific predictive model~\cite{melistas2024benchmarking}. In this thesis, we adopt a simple yet effective, \emph{empirical}, model-conditional approach for generating counterfactuals~\cite {wachter2017counterfactual} that does not rely on causal modeling. This widely used approach has proven very useful for explaining model decisions and uncovering data biases, and it has enabled a broad range of applications~\cite {verma2024counterfactual}.

\subsection{Generating Counterfactuals}
\label{sec:generating}

Given a data point $x \in \mathcal{X}$ and a classification model $c\colon \mathcal{X} \to \mathcal{Y}$, the goal of counterfactual generation is to find a realistic counterfactual $x_{\mathrm{CE}}$ that $c$ classifies as a desired label $y \in \mathcal{Y}$. Wachter et al.~\cite{wachter2017counterfactual} pose the optimization problem:

\begin{equation}
    x_{\mathrm{CE}}
    = \arg\min_{x\in\mathcal X} \ell\bigl(c(x),y\bigr),
    \label{eq:optproblem}
\end{equation}

where $\ell$ is a differentiable loss function optimized using a standard gradient descent optimizer~\cite{ruder2016overview}. Typically, $\ell$ combines a classification term, e.g., cross-entropy, to steer the optimization toward the desired label with a proximity term, e.g., $L_{2}$ distance, to keep the counterfactual close to the input. The first term seeks validity, while the second closeness as discussed in Chapter~\ref{sec:desiterata}. 

Counterfactual generation methods for tabular data have focused on refining the optimization problem in Equation~\ref{eq:optproblem} to address key aspects of counterfactual anslysis. For instance, Dandl et al.~\cite{dandl2020multi} extend the objective by adding terms with various distance metrics to accommodate mixed data and encourage sparsity, Looveren and Klaise~\cite{van2021interpretable} used prototypes for guidance, while Mothilal et al.~\cite{mothilal2020explaining} prioritize generating a diverse set of plausible counterfactuals. A central limitation of these methods is their neglect of feature dependencies~\cite{borisov2022deep}. Even with carefully chosen distance functions, there is no guarantee that the counterfactuals remain close to the data manifold~\cite{dombrowski2023diffeomorphic}. As a result, counterfactuals may deviate substantially from both the input and any realistic observation. To account for this, researchers have explored constructing connectivity graphs~\cite{poyiadzi2020face}, employing mixed-integer optimization~\cite{tsiourvas2024manifold}, or distance measures that can identify feasible paths~\cite{domnich2024enhancing}. Earlier, Chen et al.~\cite{chen2011towards,chen2012towards} had explored optimizing a joint objective that couples a discriminative term with a generative term under multivariate normal class assumptions, but the formulation was restricted to simple linear image classifiers. In general, all these approaches are hard to generalize across different models or modalities.

A common strategy is to employ a latent generative model $g\colon \mathcal{Z} \to \mathcal{X}$, to implicitly constrain the optimization, and favor generation of realistic counterfactuals. Given a latent code $z \in \mathcal{Z}$, such that $g(z) \in \mathcal{X}$, Equation~\ref{eq:optproblem} becomes:

\begin{equation}
    z_{\mathrm{CE}}
    = \arg\min_{z\in\mathcal Z} \ell\bigl(c(g(z)),y\bigr),
    \label{eq:optproblemz}
\end{equation}

and the resulting counterfactual is $g(z_{\mathrm{CE}})$. This formulation is central in the counterfactual XAI literature, including applications in tabular and image data.  

\begin{figure}[t]
	\centering
	{\includegraphics[scale=0.45]{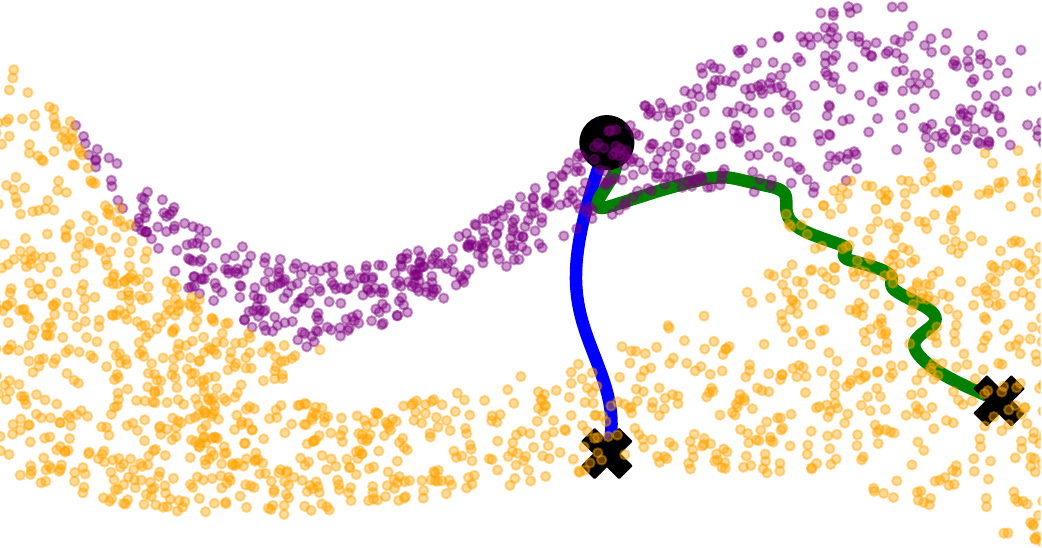}}
	\caption{Counterfactual trajectories in a VAE with a 2d latent space trained on a 3d surface with a central hole. Optimization is performed in latent space, and trajectories are decoded to the ambient space. From the black circle (purple class) to the gold target class, Euclidean gradient descent (blue) cuts across the hole and leaves the manifold, while Riemannian gradient descent under the VAE pull-back metric (green) avoids the hole and stays on the manifold.
    }
\label{fig:riem}
\end{figure}

Traditional generative models such as Variational Autoencoders (VAEs)~\cite{kingma2013auto}, Generative Adversarial Networks (GANs)~\cite{goodfellow2014generative}, and normalizing flows~\cite{papamakarios2021normalizing} can be used to consider counterfactuals onto a data manifold. Joshi et al.~\cite{joshi2018xgems,joshi2019towards} employed VAEs for tabular and image data, although the visual quality remained highly limited. Rodriguez et al.~\cite{rodriguez2021beyond} also built on VAEs to produce diverse image counterfactuals, while Jacob et al.~\cite{jacob2022steex} employed segmentation-to-image GANs~\cite{zhu2020sean} to generate more realistic visual explanations constrained on specific regions of an image. Normalizing flows have also been adopted for both tabular~\cite{duong2023ceflow} and image data~\cite{dombrowski2021diffeomorphic}. Dombrowski et al.~\cite{dombrowski2023diffeomorphic} studied the optimization problem defined in Equation~\ref{eq:optproblemz} through the lens of differential geometry~\cite{lee2003smooth} and formalized diffeomorphic counterfactuals obtained using standard gradient descent, endowed with the standard Euclidean metric, in the latent space of traditional generative models. However, because these generators do not preserve data topology, naively traversing the latent space still risks ``falling off'' the data manifold, forcing generative models to extrapolate beyond their training data and resulting in unrealistic counterfactual paths. Figure~\ref{fig:riem} illustrates counterfactual optimization in a VAE with a 2-dimensional latent space trained on a 3-dimensional surface with a hole in the middle. For visualization, we decode latent trajectories and visualize them in the original ambient space. Starting from the black circle belonging to the purple class and aiming for the gold one, Euclidean gradient descent (blue) passes through a low-density region, leaving the data manifold and yielding unrealistic counterfactual paths.

To address this, in Chapter~\ref{sec:paperA1} we endow the VAE latent space with a pull-back Riemannian metric that penalizes data-sparse regions~\cite{arvanitidis2018latent}, and we optimize counterfactuals via Riemannian gradient descent. This allows us to encourage counterfactual paths to stay on the data manifold and remain realistic, as illustrated by the green path in Figure~\ref{fig:riem}. We validate our proof-of-concept on real-world tabular datasets commonly used by the XAI community~\cite{pawelczyk2021carla}.

In computer vision, the recent success of Denoising Diffusion Probabilistic Models (DDPMs)~\cite{ho2020denoising}  created new opportunities for counterfactual image generation. Jeanneret et al.~first introduced Diffusion Models for counterfactual Explanations (DiME)~\cite{jeanneretA2022diffusion,jeanneret2022diffusion,jeanneret2024diffusion}, adapting classifier guidance~\cite{dhariwal2021diffusion} to the counterfactual generation problem, but with a high computational cost since it requires an expensive nested loop during generation.  In parallel, Augustin et al.~\cite{augustin2022diffusion} proposed a cone-projection approach to enforce semantically meaningful changes, assuming that an adversarially robust copy of the classifier is available. Yet, experimental results have shown that this auxiliary model dominates the generated explanations, obscuring the contributions of the target classifier~\cite{farid2023latent}. To enforce localized constraints, Jeanneret et al. subsequently proposed Adversarial Counterfactual Explanations (ACE)~\cite{jeanneret2023adversarial}, a two-stage pipeline that first employs a DDPM to remove high-frequency artifacts and turn adversarial examples~\cite{madry2018towards} into semantically meaningful counterfactuals and then uses RePaint~\cite{lugmayr2022repaint}, a diffusion-based inpainting method, to enforce localized changes. However, since the inpainting step does not incorporate the target classifier during inpainting, it cannot guarantee that outputs remain valid counterfactuals. Despite these significant advances, diffusion-based counterfactual explanation methods continued to demand large amounts of memory and incur long runtimes, limiting their scalability for large-scale analysis and studies~\cite{vath2023diffusion}.

Other diffusion-based approaches for visual counterfactual explanations~\cite{sobieski2024global,jeanneret2024text} adopt a black-box setup without requiring access to the gradients of the target classifier, relying instead on well-trained foundational text-to-image, latent diffusion models, e.g., Stable Diffusion~\cite{rombach2022high}, or diffusion autoencoders with decoupled representations~\cite{preechakul2022diffusion}, as well as on the deterministic setup -- inversion and sampling -- of Denoising Diffusion Implicit Models (DDIMs)~\cite{song2021denoising}. 

In Chapter~\ref{sec:paperA2}, inspired by DiME~\cite{jeanneret2022diffusion} and ACE~\cite{jeanneret2023adversarial}, we address the key challenges of diffusion-based methods -- memory usage, computational cost, and validity -- by proposing a fast, conditional-inpainting method for visual counterfactual explanations. In Chapter~\ref{sec:paperB2}, we adapt it to the specific requirements of fetal ultrasound quality assessment. For a background on the necessary tools to build diffusion-based counterfactual generation methods, refer to Chapter~\ref{sec:diffusion}.

\subsection{Applications of Counterfactuals}
\label{sec:applications}

Wachter et al.~\cite{wachter2017counterfactual} originally proposed counterfactual explanations as a general post-hoc XAI method to understand a classifier’s decisions or dataset biases.
This approach has since enabled a broad spectrum of applications, including counterfactual XAI, robustness testing, synthetic data augmentation, machine teaching, algorithmic resource, and region-constrained visual explanations.

Beyond the standard methods discussed in Section~\ref{sec:generating}, there is a line of work that focuses on explaining a classifier’s outcome by gradually exaggerating the semantic effect of a target class. Chen et al.~\cite{chen2011towards} and Singla et al.~\cite{Singla2020Explanation}  proposed traversing the data manifold across the decision boundary, providing users with greater control and transparent insight into how feature changes drive the prediction. Similarly, Schutte et al.~\cite{schutte2021using}, inspired by~\cite{lang2021explaining}, employ StyleGAN~\cite{karras2019style} to learn a mapping between latent vectors and images and gradually shift the latent representation along the optimal direction to alter the model’s prediction. Although these approaches are valuable for explaining medical image classifiers and understanding disease progression~\cite{singla2023explaining}, they are typically based on monolithic GAN architectures that require joint training of generative and classification models. To address this, Cohen et al.~\cite{cohen2021gifsplanation} propose to solve Equation~\ref{eq:optproblemz} by traversing the latent space of a simple, well-trained autoencoder~\cite{mousavi2017deepcodec} as in~\cite{dhurandhar2018explanations} and saving the trajectories as short video clips, which illustrate both why a prediction was made and how the classifier represents the target class. 

In Chapter~\ref{sec:paperA1}, we present a proof-of-concept for generating realistic counterfactual paths via Riemannian latent space traversal and demonstrate its effectiveness on real-world tabular data. In Chapter~\ref{sec:paperB2}, we address the limitation of diffusion-based methods to visualize counterfactual paths by introducing an iterative approach that steers toward higher-confidence outputs, enabling broader changes and proving ideally suited to fetal ultrasound quality assessment.

Another branch of work centers on evaluating model robustness. Early efforts used counterfactuals for model~\cite{yousefzadeh2019debugging,gan2021automated} and dataset debugging~\cite{qi2021improving}, exposing fairness issues~\cite{fawkes2022selection} and social biases~\cite{kusner2017counterfactual,ustun2019actionable}. In computer vision, early explanation methods~\cite{joshi2019towards,Singla2020Explanation} demonstrated the effective use of counterfactuals for bias detection, leading to a line of work that assesses biases under controlled variations and distribution shifts. Dash et al.~\cite{dash2022evaluating} combine structural causal models~\cite{pawlowski2020deep} with adversarially learned inference~\cite{dumoulin2017adversarially} to evaluate and regularize biases. Prabhu et al.~\cite{prabhu2023lance} produce language-guided counterfactual images, using Large Language Models (LLMs)~\cite{chang2024survey} and diffusion-based image editing via textual inversion~\cite{mokady2023null}, to stress‑test visual models. Similarly, Le et al.~\cite{le2023coco} employ prompt-to-prompt image editing~\cite{hertz2023prompttoprompt} to construct a multimodal image–caption dataset and detect biases in Vision Language Models (VLMs)~\cite{zhang2024vision}. Lai et al.~\cite{lai2024improving} and Yu et al.~\cite{yu2024revisiting} introduce counterfactual datasets and contrastive learning frameworks~\cite{jaiswal2020survey} to enhance concept understanding and fine‑grained localization. Zhang et al.~\cite{zhang2024learning} curate a Visual-Question-Answering (VQA) counterfactual dataset designed to evaluate modern large VLMs~\cite{yin2024survey}. Recently, Dimitrakopoulos et al.~\cite{dimitrakopoulos2025pigs} introduced the phenomenon of semantic overconfidence by evaluating deep image classifiers with factual–counterfactual pairs, showing that confidence scores can remain unchanged when semantically strong but class‑irrelevant features are added or removed. 

When introducing our fast region-constrained counterfactual generation method in Chapter~\ref{sec:paperA2}, we also demonstrate its effectiveness in identifying model biases across multiple datasets. We achieve this with a novel pipeline that detects and quantifies shortcut learning for localized shortcuts such as devices in medical imaging. In parallel, Pérez-García and Bond-Taylor, et al.~\cite{perez2024radedit} proposed RadEdit, a text-guided, diffusion-based image editing method that relies on available masks to localize changes, designed for the same debugging task. In contrast, our method leverages classifier-guided~\cite{dhariwal2021diffusion} edits without any mask annotations, requiring only coarse shortcut labels to train a shortcut classifier and computing self-optimized masks on-the-fly during optimization.

Rather than explaining individual model predictions, these approaches apply counterfactual XAI principles to expose data biases~\cite{wachter2017counterfactual},  providing an alternative explanation for the association between the data and the target label~\cite{Singla2020Explanation}. Most focus on evaluating robustness under distribution shifts, while some use counterfactual data augmentation to improve out‑of‑domain generalization and mitigate bias~\cite{zhang2024vision,lai2024improving,yu2024revisiting}.  Another line of work explicitly generates counterfactual examples to enrich training datasets. For instance, early methods~\cite{rasouli2021analyzing,hasan2022data} generate counterfactual explanations to augment tabular data and enhance model robustness, while Temraz and Keane~\cite{temraz2022solving} use them to address class imbalances. In other domains, counterfactual data augmentation has been used to mitigate gender stereotypes in LLMs~\cite{zmigrod2019counterfactual} or build robust robotics~\cite{pitis2020counterfactual} and recommendation systems~\cite{wang2021counterfactual}. In computer vision, Singla and Murali et al.~\cite{singla2023augmentation} used counterfactuals that lie close to the decision boundary to fix overconfident visual classifiers. Other works use counterfactuals to train robust image classifiers that do not rely on shortcuts to make predictions~\cite{chang2021towards,qiang2022counterfactual}.

In Chapter~\ref{sec:paperA2}, we generate shortcut counterfactuals to detect shortcut learning in medical image disease classifiers, while in Chapter~\ref{sec:paperB2}, we visualize counterfactual paths that steer toward higher-quality images in fetal ultrasound quality assessment. Although not part of our scope, these could easily extend to augment training datasets and mitigate shortcut learning~\cite{chang2021towards,qiang2022counterfactual} in Chapter~\ref{sec:paperA2}, and to improve fine-grained ultrasound analysis~\cite{montero2021generative} in Chapter~\ref{sec:paperB2}.

With deep learning models now achieving expert-level performance~\cite{de2018clinically,esteva2017dermatologist}, it is natural to explore whether they can guide and improve human learning. The seminal work of Goyal et al.~\cite{goyal2019counterfactual} on counterfactual visual explanations showcased their value in machine teaching, a discipline devoted to selecting examples that optimize human learning~\cite{zhu2015machine,mac2018teaching}.  Compared to saliency‑map methods like Grad‑CAM~\cite{selvaraju2017grad}, counterfactual explanations more effectively help people understand the discriminative features~\cite{goyal2019counterfactual}. In other domains, discovery‑oriented approaches~\cite{jumper2021highly} use generative models and LLMs to synthesize representations for concept learning~\cite{chiquier2024evolving}, while specialized methods detect subtle textural differences~\cite{dunlap2025vibecheck} or use motion magnification to help users understand fine‑grained variations within videos~\cite{liu2005motion,wu2012eulerian,oh2018learning}. Very recently, Chiquier and Avrech et al.~\cite{chiquier2025teaching} used text‑to‑image diffusion models to generate short clips transitioning from original to counterfactual images, with localized changes --  similar to counterfactual explanations methods that progressively exaggerate a target class’s semantics~\cite{Singla2020Explanation,cohen2021gifsplanation} -- effectively teaching humans to distinguish fine‑grained classes and highlighting the promise of counterfactual visualization for advancing visual learning and scientific research.

Our approach in Chapter~\ref{sec:paperB2} allows for clear visualization of the counterfactual paths for the fine‑grained fetal ultrasound quality assessment task.  We believe that this offers strong potential for personalized education in clinical training of sonographers and enabling non-experts to annotate datasets similar to~\cite{chiquier2025teaching}.

Algorithmic recourse applications aim beyond model explanations by providing users with actionable suggestions to challenge predictions when necessary and adjust future behavior to achieve a more favorable result~\cite{wachter2017right}. Ustun et al.~\cite{ustun2019actionable} and Karimi et al.~\cite{karimi2020algorithmic,karimi2021algorithmic} emphasized the need for actionability in such applications, where the goal of counterfactuals is to suggest minimal, feasible interventions. For example, in credit scoring, advising users to alter immutable identity features, such as the user's nationality, would be impractical. To ensure feasibility, recourse methods~\cite{karimi2020algorithmic,karimi2021algorithmic} usually rely on causal frameworks~\cite{pearl2009causality}. 

Similarly, in visual explanation applications, region constraints are imposed to change only specific parts of the image. However, imposing hard constraints based on what we believe to be useful a priori, \emph{independent} of the model under observation --  as in very recent works~\cite{sobieski2024rethinking,qiao2025counterfactual} following our conditionally inpainting method proposed in Chapter~\ref{sec:paperA2} --  could lead to missing crucial information. 
We argue that even if these may yield to more intuitively appealing counterfactual explanations, the model under observation may still depend on spurious shortcuts learned from the observed training dataset. We instead use a self‐optimizing scheme that automatically determines regions based on the target model's behavior.  We therefore advise caution when applying region‑constrained explanation methods that restrict counterfactual changes solely to prior beliefs or causal assumptions, as they risk overlooking critical spurious shortcuts that can potentially explain, drive, or influence the target model's decision.

\subsection{Evaluation of Counterfactuals}
\label{sec:evaluations}

Similar to other explanability approaches, counterfactual explanations can be very challenging to evaluate. Although qualitative user studies are essential, they require substantial time, specialized expertise, and financial resources, which limit their adoption in large-scale evaluations~\cite{verma2024counterfactual}. For this reason, existing benchmarks~\cite{hvilshoj2021quantitative,pawelczyk2021carla,vath2023diffusion,bayrak2024evaluation,velazquez2023explaining} focus on formalizing the desiderata described in Section~\ref{sec:desiterata} into standardized evaluation metrics and establishing systematic protocols for evalation. Next, we provide a summary of the essential evaluation criteria and metrics used in the literature.

\textbf{Validity:}  A counterfactual explanation is valid if and only if it changes the target model’s prediction to the desired label. Most researchers measure this with Flip Ratio (FR), the proportion of test instances whose prediction flips to the target class~\cite{verma2024counterfactual}. Alternatively, validity can be assessed via classifier confidence by reporting the counterfactual’s predicted probability or by computing the Bounded KL (BKL) divergence --  introduced in the first implementation~\cite{jeanneretA2022diffusion} of DiME~\cite{jeanneret2022diffusion,jeanneret2024diffusion} -- which measures the similarity between the prediction and the one‑hot target label, where lower divergence indicates closer alignment.  Apart from metrics such as FR and BKL, in Chapters~\ref{sec:paperA2} and~\ref{sec:paperB2}, we employ Mean Absolute Difference (MAD) as the average absolute change in model confidence between original and counterfactual examples across the test set. 

\textbf{Realism:} A counterfactual explanation is realistic when it lies close to the data manifold and could plausibly appear in the training set. Early works evaluate data fidelity by measuring the average distance to the k-nearest data points~\cite{back2020parallel}, or using reconstruction-based metrics~\cite{mahajan2019preserving,van2021interpretable}. In Chapter~\ref{sec:paperA1}, we compute the Euclidean distance in feature space between counterfactuals and their nearest training data point, and monitor it throughout the entire counterfactual trajectory.  For visual explanations, researchers naturally adopt the Fréchet Inception Distance (FID)~\cite{heusel2017gans} from the image generation community, measuring it between original images and their valid counterfactuals. To correct for bias from unchanged pixels in region‑constrained counterfactuals, Jeanneret et al.~\cite{jeanneret2023adversarial} proposed sFID, which simply splits the dataset into two subsets, generates counterfactuals for one subset, computes FID against the other, repeats this process across ten random splits, and reports the average score. Apart from the standard FID, in Chapter~\ref{sec:paperB2}, we use Fréchet SonoNet Distance (FSD)~\cite{lee2020generating}, which is tailored to measuring image fidelity for fetal ultrasound.

\textbf{Closeness:} Counterfactuals should reflect the ``closest possible world'' to the input. Standard $L_{p}$ norms in the input feature space are commonly used. However, for visual explanations, pixel‑space distances or perceptual metrics such as Structural Similarity Index Measure (SSIM)~\cite{wang2004image} may be misleading, since small pixel changes often fail to produce realistic changes while multiple equally plausible counterfactuals may appear perceptually similar to the original image. For general vision benchmarks, e.g, ImageNet~\cite{deng2009imagenet} and BD100k~\cite{yu2020bdd100k}, Khorram and Fuxin~\cite{khorram2022cycle} proposed the Counterfactual Transition (COUT) metric, which adapts the insertion–deletion metric~\cite{petsiuk2018rise} by gradually integrating counterfactual changes into the original image and measuring transition probabilities. Jeanneret et al.\cite{jeanneret2023adversarial} introduced SimSiamSimilarity ($S^3$), a perceptual distance computed using a SimSiam network~\cite{chen2021exploring}. Similar feature‑based measures, such as Learned Perceptual Image Patch Similarity (LPIPS)~\cite{zhang2018unreasonable}, are also used to measure the closeness~\cite{vath2023diffusion}.  
On specialized face datasets, e.g, CelebA~\cite{liu2015deep} and CelebAHQ~\cite{lee2020maskgan}, sparsity is usually measured by the Mean Number of Attributes Changed (MNAC)~\cite{keane2020good,rodriguez2021beyond} using oracle models like VGGFace2~\cite{cao2018vggface2}, while identity preservation~\cite{ye2021deep} is evaluated with Face Verification Accuracy~\cite{ye2021deep}. To mitigate saturation in FVA, Jeanneret et al. \cite{jeanneret2023adversarial} proposed Face Similarity (FS) instead, computed as the cosine similarity between original and counterfactual embeddings in the VGGFace2 feature space~\cite{cao2018vggface2}. 

In Chapter~\ref{sec:paperB2}, we introduce SonoSim, a fetal ultrasound metric that computes cosine similarity between original and counterfactual images in the feature space of SonoNet~\cite{baumgartner2017sononet} (similar to FSD~\cite{lee2020generating}), since pixel‑based measures can misrepresent realistic improvements in the context of fetal ultrasound quality assessments. Inspired by face verification metrics~\cite{ye2021deep} and Gabler and Nissen et al.~\cite{gabler2023fetal}, we also implement a fetal re‑identification metric to measure whether counterfactuals preserve the identity of the original fetus. In Chapet~\ref{sec:paperB1}, we move beyond explanation methods by generating synthetic pseudo-normal fetal head images from abnormal inputs, and conduct an ablation study of similarity metrics, such as SSIM~\cite{wang2004image}, LPIPS~\cite{zhang2018unreasonable}, and DeepSim~\cite{czolbe2023semantic}, within our reconstruction‑based out‑of‑distribution detection pipeline.

\textbf{Oracle:} Standard validity metrics rely on the target classifier, making them vulnerable to adversarial attacks and unable to identify out-of-distribution counterfactuals. Hvilshøj et al.~\cite{hvilshoj2021quantitative} recommended using oracle models trained independently on the same dataset to achieve more reliable evaluations.  In Chapter~\ref{sec:paperB2}, we employ a progressive concept bottleneck model~\cite {lin2022saw} as an oracle that provides not only coarse estimates of overall fetal ultrasound image quality but also fine‑grained assessments of individual anatomical structures, enabling more precise evaluation in the context of fetal ultrasound quality assessment.

\textbf{Efficiency:} An important aspect to consider is the time required to generate counterfactuals, which can be averaged across a batch of inputs~\cite{verma2024counterfactual}. Väth et al.~\cite{vath2023diffusion} demonstrated a systematic framework with a minimal set of metrics to quantitatively evaluate diffusion-based visual explanation methods, highlighting high memory consumption and long runtimes as key barriers to large‑scale applications. In Chapter~\ref{sec:paperA2}, we present our efficient method that is approximately up to 20 times faster than the baselines, requiring fewer computational resources, thereby enabling the application of our shortcut detection pipeline.

\textbf{Bias Detection:} Counterfactuals can reveal data biases. Following~\cite{joshi2019towards}, Singla et al.~\cite{Singla2020Explanation} measure the fraction of counterfactuals for which an external oracle predicts a different protected attribute than the original input. Jeanneret et al~\cite{jeanneret2022diffusion} argued that penalizing multiple attribute changes via metrics like MNAC~\cite{rodriguez2021beyond} can contradict the goal of uncovering shortcuts and introduced Correlation Difference (CD) to capture subtle attribute dependencies. However, these approaches lack mechanisms for detecting and quantifying shortcuts at both the instance and dataset levels. To this end, in Chapter~\ref{sec:paperA2}, we introduce a novel pipeline that uses our fast counterfactual generator and measures the magnitude of target model prediction change between original and shortcut counterfactuals in terms of Mean Absolute Difference (MAD), and their Mean confidence Difference (MD) across shortcut label subsets, effectively quantifying and detecting target model reliance on shortcut features in biased training sets.

\textbf{Other Metrics:} Several works have examined different aspects of counterfactual evaluation, including diversity~\cite{dandl2020multi,mothilal2020explaining,rodriguez2021beyond,jeanneret2022diffusion} and violations of causal constraints~\cite{karimi2020algorithmic,karimi2021algorithmic,pawelczyk2021carla}. Although causal counterfactual editing approaches do not primarily aim to explain a target model's behavior~\cite {melistas2024benchmarking}, they use effectiveness~\cite{monteiro2023measuring} and minimality~\cite{sanchez2022diffusion} metrics that correspond to validity and closeness, respectively. Very recently, Spyrou et al.~\cite{spyrou2025causally} proposed VLM-based evaluation metrics to assess these properties, leveraging modern large multimodal models.

\newpage
\section{Tools Built on Generative Diffusion Models}
\label{sec:diffusion}

\begin{figure}[H]
	\centering
	{\includegraphics[scale =0.45]{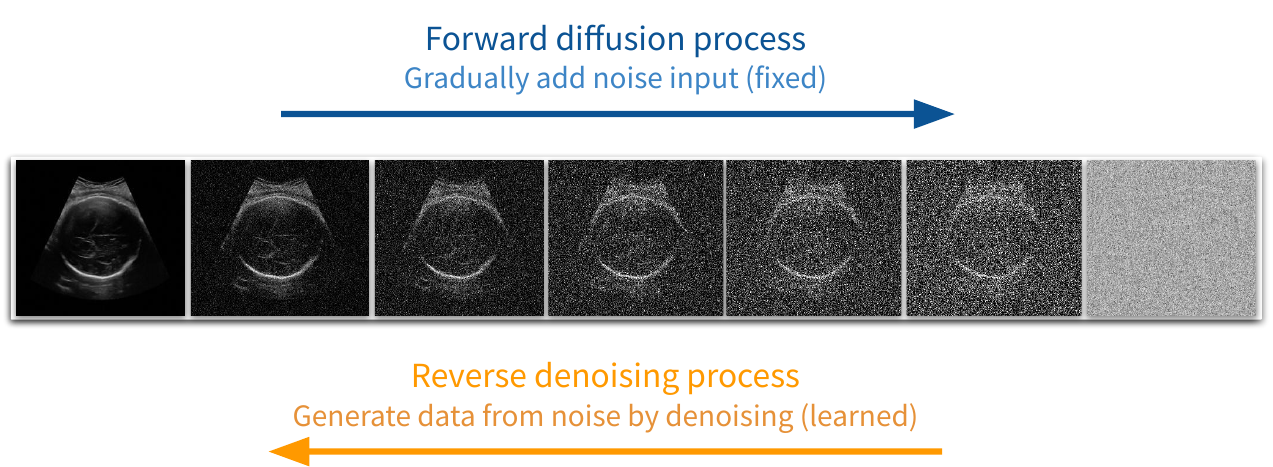}}
	\caption{Froward and reverse process of diffusion models.}
\label{fig:diffusion}
\end{figure}

Denoising Diffusion Probabilistic Models (DDPMs)~\cite{sohl2015deep,ho2020denoising} have rapidly become the cornerstone of modern computer vision, due to their remarkable robustness and scalability. Figure~\ref{fig:diffusion} illustrates the core mechanisms of DDPMs, highlighting the forward process and reverse process. The \emph{fixed} forward diffusion (q) gradually corrupts a clean image of a fetal head until it becomes pure noise, while the \emph{generative} reverse process (p) starts from noise and progressively generates an image of a fetal head through iterative denoising. 

In this Chapter, we present key tools built on diffusion models. Chapter~\ref{sec:ungen} introduces main concepts of unconditional generation. Chapter~\ref{sec:inpainting} covers the adopted approach for image inpainting, while Chapter~\ref{sec:guideddiffusion} explores classifier-guided diffusion and its adaptations for counterfactual explanations. Finally, Chapter~\ref{sec:control} briefly reviews alternative approaches to controllable generation.

\subsection{Unconditional Generation}
\label{sec:ungen}

Given a data distribution $x_0 \sim q(x_0)$, the forward process produces noisy images $x_t$ by gradually adding Gaussian noise at each time step $t$. Specifically,  a clean image \(x_0\) is gradually corrupted as follows:
\begin{equation}
q(x_t \mid x_{t-1})
= \mathcal{N}\left(\sqrt{1-\beta_t} x_{t-1}, \beta_t I\right),
\quad t = 1,\dots,T,
\label{eq:forward}
\end{equation}

where $\beta_t \in (0,1)$ is a predefined schedule that controls the variance of the noise added per step, and $I$ is the identity matrix. For sufficiently large $T$ and an appropriate scheduling choice,  $x_T$ approaches an isotropic Gaussian~\cite{ho2020denoising}. Using the re-parametrization trick and defining $\alpha_t=1-\beta_t$ and $\overline{\alpha_t}=\prod_{s=1}^t \alpha_s$, a noisy image can be directly sampled given a clean input image $x_0$:

\begin{equation}
x_t
= \sqrt{\bar\alpha_t}\,x_0 \;+\;\sqrt{1-\bar\alpha_t}\,\epsilon,
\quad \epsilon \sim \mathcal{N}(0,I),
\label{eq:diffusion_kernel}
\end{equation}

The generative reverse process is then modeled as Gaussian transitions,
\begin{equation}
p_\theta(x_{t-1}\mid x_t)
= \mathcal{N}\bigl(\mu_\theta(x_t,t),\,\Sigma_\theta(x_t,t)\bigr).
\label{eq:reverse}
\end{equation}

where $x_T \sim \mathcal{N}\left(0, I\right)$.
In practice, a neural network denoiser $\epsilon_\theta\left(x_t, t\right)$, typically implemented with a U-Net~\cite{ronneberger2015u}, predicts the noise $\epsilon$ of Equation~\ref{eq:diffusion_kernel} rather than directly predicting the mean $\mu_\theta\left(x_t, t\right)$, yielding: 

\begin{equation}
    \mu_\theta\left(x_t, t\right)=\frac{1}{\sqrt{1-\beta_t}}\left(x_t-\frac{\beta_t}{\sqrt{1-\bar{\alpha}_t}} \epsilon_\theta\left(x_t, t\right)\right).
\label{eq:diffmu}
\end{equation}

The variance $\Sigma_\theta(x_t,t)$ can be fixed to a predefined constant or learned with another neural network head.
Although a DDPM can be viewed as a VAE~\cite{kingma2013auto} to derive a Variational Lower Bound (VLB), Ho et al.~\cite{ho2020denoising} showed that fixing the variance of the revere process and simply minimizing the mean squared error between the true $\epsilon$ and its prediction $\epsilon_\theta\left(x_t, t\right)$ is sufficient to achieve excellent results. The simple training objective across all time steps is defined as:

\begin{equation}
\mathcal{L_{\text{simple}}}
=  \mathbb{E}_{t,x_0,\epsilon}
\bigl\lVert \epsilon \;-\;\epsilon_\theta(x_t,t)\bigr\rVert^2,
\label{eq:simpleloss}
\end{equation}

where $x_t$ is efficiently sampled using Equation~\ref{eq:diffusion_kernel} during training. Nichol and Dhariwal~\cite{dhariwal2021diffusion} adapted a hybrid objective that jointly optimizes $\epsilon_\theta\left(x_t, t\right)$ and $\Sigma_\theta(x_t,t)$, blending Equation~\ref{eq:simpleloss} with a VLB loss term to learn reverse process variances.  Their approach can achieve high-quality sampling with fewer steps and retains a straightforward, stable training procedure, in contrast to the adversarial objectives of GANs~\cite{jeanneret2023adversarial}, which are difficult to optimize.

A popular variant is Denoising Diffusion Implicit Models (DDIMs)~\cite{song2021denoising}, which employ a non‑Markovian forward process and reinterpret the generative process as a deterministic ordinary differential equation, in contrast to the stochastic reverse process used in DDPMs~\cite{song2020score,ho2020denoising}. Song et al.~\cite{song2021denoising} showed that a pre‑trained denoiser $\epsilon_\theta\left(x_t, t\right)$ -- trained as described above -- can also be used in DDIMs to define a deterministic mapping between noisy and clean images, allowing samplings with far fewer steps and image editing tasks with DDIM version, but at the expense of losing the inherent diversity of stochastic DDPM sampling. Moreover, latent diffusion models~\cite{rombach2022high} encode clean images into a lower-dimensional latent space with a well-trained autoencoder and run the diffusion process in that latent space to reduce compute and memory while preserving high-resolution sample quality after decoding. In general, diffusion models can also be trained conditionally with text or label embeddings~\cite{ho2021classifier}.

\begin{figure}[t]
	\centering
	{\includegraphics[scale =0.45]{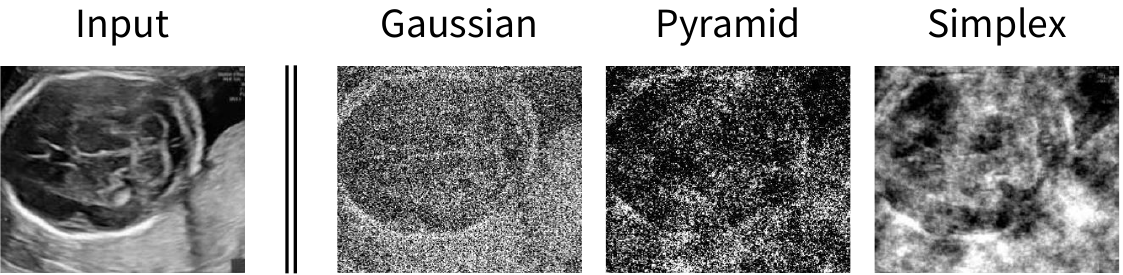}}
	\caption{Selected different noise types in DDPMs. Figure adopted from~\cite{olsen2024unsupervised}.}
\label{fig:noises}
\end{figure}

Apart from Gaussian corruption (Equation~\ref{eq:diffusion_kernel}), researchers have experimented with alternative noise types and explored the role of noise in image generation. Rissanen et al.~\cite{rissanen2023generative} introduced inverse heat dissipation that replaces Gaussian noise with a stochastic reversal of the heat equation to blur images and account for the multi-scale nature of image data. Hoogeboom and Salimans~\cite{hoogeboom2022blurring} unified standard Gaussian Diffusion with deterministic blur within a generalized blurring framework. Bansal et al.~\cite{bansal2023cold} demonstrated with Cold Diffusion that fully deterministic corruptions such as successive blurs, masking, or other arbitrary degradations can replace Gaussian noise in the forward process while preserving a similar sampling algorithm to DDPM or DDIM  in the reverse process. In medical imaging, Kascenas et al.~\cite{kascenas2023role} discussed how tailoring noise types can improve image generation and downstream tasks. Wyatt et al.~\cite{wyatt2022anoddpm} replace Gaussian with Simplex in DDPMs noise to enhance unsupervised anomaly tumor detection in brain MRI. Similarly, Frotscher et al.~\cite{frotscher2023unsupervised} employed Pyramid noise to improve lesion segmentation in multiple sclerosis scans. Inspired by these advances, in Chapter~\ref{sec:paperB1}, we present the first comprehensive evaluation of different noise types in DDPMs for the fetal ultrasound setting (Figure~\ref{fig:noises}), along with a noise-agnostic framework for unsupervised anomaly detection.

Finally, Song et al.~\cite{song2019generative} showed that diffusion models can be interpreted as score matching functions~\cite{hyvarinen2005estimation}, where the ``score'' refers to the gradient of log-density with respect to the data. Score-based generative modeling~\cite{song2019generative,song2020score} allows sampling from the clean data distribution by iteratively applying a time‑dependent score function $\nabla_{x_t}\log p_t(x_t)$. In other words, at each step $t$, the score function indicates in which direction to move to get closer to the clean data manifold. Concretely, given a pretrained denoiser $\epsilon_\theta\left(x_t, t\right)$, that predicts the noise corrupting a sample, the corresponding score can be retrieved as:

\begin{equation}
\nabla_{x_t}\log p(x_t)
= -\frac{1}{\sqrt{1 - \bar{\alpha}_t}}\;\epsilon_{\theta}(x_t, t).
\label{eq:score}
\end{equation}

Note that scores refer to separate functions for each time step $t$, and during training, the denoiser is explicitly conditioned on the input $t$ --  for simplicity, we omit both the dependency on $t$ and the trainable parameters $\theta$ in the notation. This interpretation provides a natural way not only for sampling from the prior data distribution but also for performing Bayesian inference to sample from the posterior for conditional generation, as discussed in Chapter~\ref{sec:guideddiffusion}.

\subsection{Image Inpainting}
\label{sec:inpainting}

\begin{figure}[H]
	\centering
	{\includegraphics[scale =0.42]{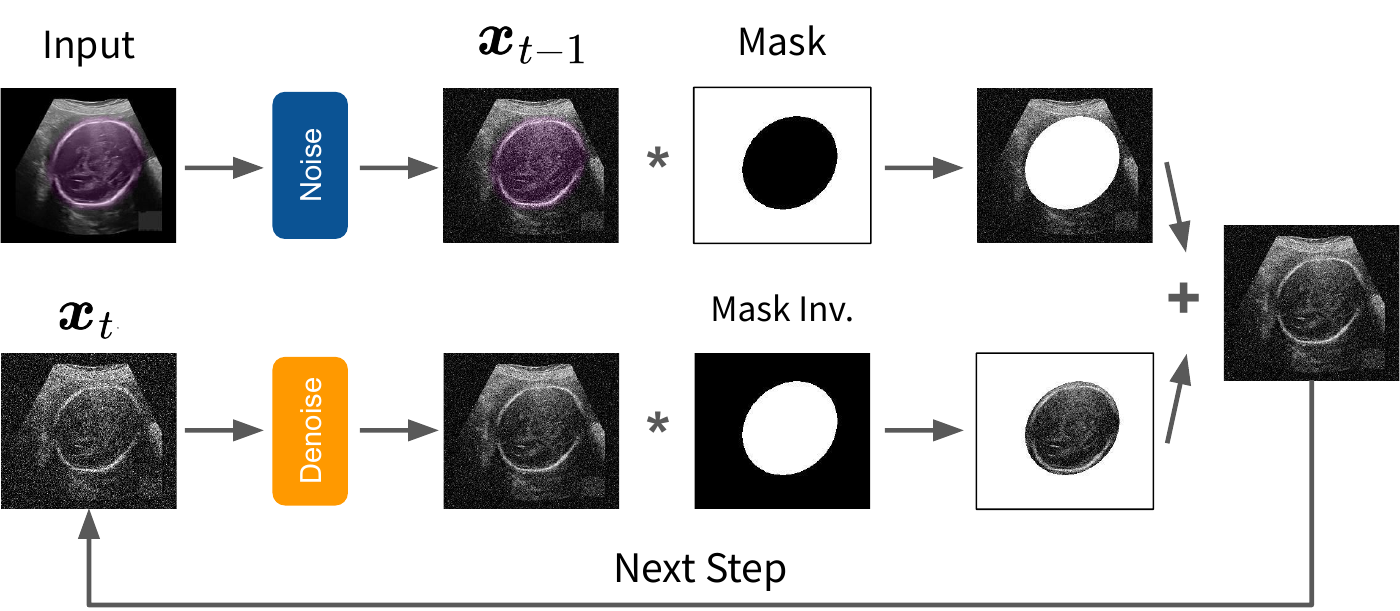}}
	\caption{Overview of RePaint~\cite{lugmayr2022repaint}. At each step of the generation process, a known region is sampled from the clean input image using the forward process (noise), while the inpainted part is sampled using a pre-trained denoiser, which serves as a generative prior (denoise).}
\label{fig:repaint}
\end{figure}

The seminal work RePaint by Lugmayr et al.~\cite{lugmayr2022repaint} popularized the use of generative diffusion models for image inpainting, a task that aims to plausibly fill or reconstruct missing, damaged, or masked regions of an image~\cite{elharrouss2020image}. More formally, given an image $x$ and an arbitrary binary mask $m$, the objective of image inpainting is to preserve the known region $m \odot x$ unchanged while synthesizing new content, or restoring corrupted content, in the unknown region $(1 - m) \odot x$. RePaint is a simple yet effective diffusion-based approach that leverages a pre-trained, unconditional Gaussian DDPM~\cite{ho2020denoising} as a generative prior, while conditioning the generation process by sampling the unmasked regions from the input image. Figure~\ref{fig:repaint} provides an overview of the RePaint method on a fetal head ultrasound example, where the inpainting is constrained within the fetal head, ignoring variations outside the region of interest.

In particular, RePaint simply modifies the standard reverse generative process to condition on the given image content using a binary mask, without any additional training.  More specifically, at each reverse diffusion step, RePaint first samples known pixels in the given image using the forward process (Equation~\ref{eq:diffusion_kernel}) and unknown pixels using the reverse generative process (Equations~\ref{eq:reverse}). Then, the known region is reinserted from the original input image by simple mask blending. The modified Gaussian DDPM denoising process for RePaint can be summarized as follows,

\begin{align}
x^{\text{known}}_{t-1}
&\sim \mathcal{N}\!\left(\sqrt{\bar{\alpha}_{t-1}}\,x_0,\; (1-\bar{\alpha}_{t-1})\,I\right) \label{eq:kernel}\\
x^{\text{unknown}}_{t-1}
&\sim \mathcal{N}\!\left(\mu_\theta(x_t,t),\; \Sigma_\theta(x_t,t)\right)\\
x_{t-1}
&= m \odot x^{\text{known}}_{t-1} \;+\; (1-m) \odot x^{\text{unknown}}_{t-1} \label{eq:inpaint}
\end{align}

where $m$ is a binary mask, $x_0$ is the original clean input image, $\mu_{\theta}(x_t)$ is computed using Equation~\ref{eq:diffmu}, $\Sigma_{\theta}(x_t)$ is learned or predefined as previously described, and Equation~\ref{eq:kernel} is equivalent to Equation~\ref{eq:diffusion_kernel}.

Following RePaint, CoPaint~\cite{zhang2023towards} builds on deterministic DDIM~\cite{song2021denoising} and jointly evolves known and unknown regions with a soft constraint to reduce boundary artifacts. LatentPaint~\cite{corneanu2024latentpaint} operates in the latent space of a pre-trained latent-diffusion model, adding an information-propagation module for fast inference. Textual inversion~\cite{mokady2023null}, require pre-trained text-conditional diffusion models, and uses DDIM inversion~\cite{song2021denoising} for text-guided masked edits.

In Chapter~\ref{sec:paperB1}, we integrate RePaint’s modified denoising into our noise-agnostic framework for reconstruction-based unsupervised anomaly detection and evaluated it on different noise types, such as Simplex~\cite{wyatt2022anoddpm} and Pyradim~\cite{frotscher2023unsupervised}. Trained only on ultrasound images of normal healthy fetal brains, which are more readily available than rare abnormal cases, our generative priors reconstruct abnormal regions as pseudo-normal ones, where a segmentation model provides the mask that constrains changes to the fetal head region of interest, as in Figure~\ref{fig:repaint}.

In the context of diffusion-based counterfactual generation, ACE~\cite{jeanneret2023adversarial} employs RePaint~\cite{lugmayr2022repaint} as a post-processing step to obtain region-constrained counterfactuals. First, a DDPM~\cite{ho2020denoising} converts an adversarial attack~\cite{madry2018towards} into a semantic pre-explanation, and a binary mask is obtained by thresholding its difference from the input. Second, it generates the final counterfactual, which matches the original input outside the mask and remains close to the pre-explanation within the mask. Yet, RePaint can drift from the target class and undermine counterfactual validity, i.e, the class label can change again after inpainting. To address this, in Chapter~\ref{sec:paperA2}, we introduce class-conditional inpainting with guidance from the target classifier in a single sampling step. In Chapter~\ref{sec:guideddiffusion}, we discuss the background on guided diffusion that enables this design.

\newpage
\subsection{Guided Diffusion}
\label{sec:guideddiffusion}
Dhariwal and Nichol~\cite{dhariwal2021diffusion}, inspired by the success of GANs~\cite{goodfellow2014generative} for conditional image generation~\cite{mirza2014conditional} and conditional score-based models~\cite{song2021scorebased}, popularized conditional generation with diffusion models.
Using the Bayes rule, 
$
p(x_t \mid y) = \frac{p(y \mid x_t)\,p(x_t)}{p(y)}
$, 
and interpreting diffusion models as a score-based function~\cite{song2019generative,song2020score}, the conditional score function~\cite{song2021scorebased}, can be written as two terms:

\begin{equation}
    \nabla_{x_t} \log p(x_t \mid y)
= \nabla_{x_t} \log p(x_t)
+ \nabla_{x_t} \log p(y \mid x_t)
\label{eq:bayesianinfer}
\end{equation}

where the prior term can be estimated using a pre-trained unconditional denoiser $\epsilon_{\theta}(x_t,t)$ (Equation~\ref{eq:score}), and the second is a gradient correction term steering the generation towards condition $y$.  Given that the likelihood term
depends on \emph{noisy} input $x_t$, early approaches utilized time-dependent guidance models. 
Dhariwal and Nichol~\cite{dhariwal2021diffusion} and Song et al.~\cite{song2021scorebased} trained time-dependent classifiers $p(y \mid x_t)$ on \emph{noisy} images, $x_t$ for conditional image generation. Following classifier guidance~\cite{song2021scorebased,dhariwal2021diffusion}, Zhao et al.~\cite{zhao2022egsde} designed time-dependent guidance functions for image-to-image translation, and Lie et al.~\cite{liu2023more} fine-tuned pre-trained models on noisy inputs to enable more control, such as language-guided generation with CLIP~\cite{radford2021learning} and image-guided generation for style transfer~\cite{pegios2020improving}.

\begin{figure}[t]
	\centering
	\subfloat[\scriptsize At each step, gradients of the noisy likelihood are computed directly on noisy images using a classifier trained on noisy inputs.]{\includegraphics[scale = 0.25]{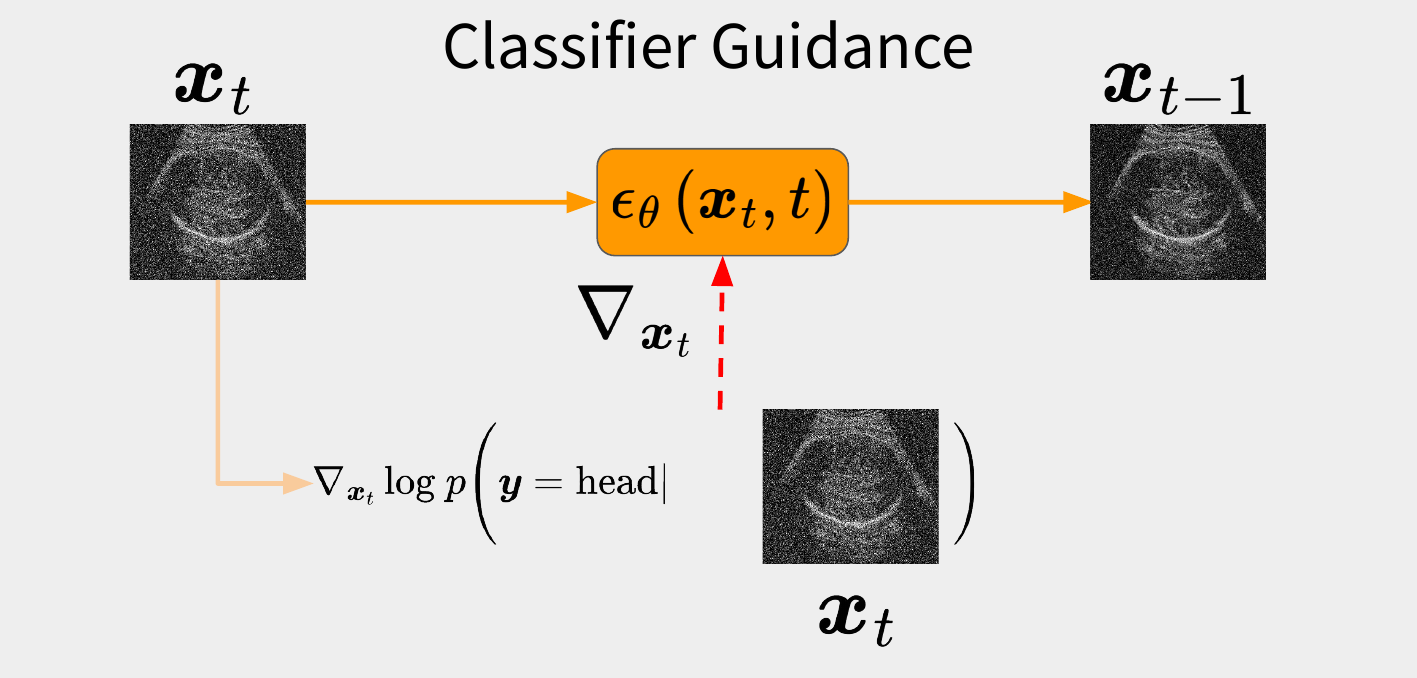}} \hspace{0.1px} 
	\subfloat[\scriptsize A clean image is obtained via an inner reverse loop (left) at each step, and gradients are estimated on the clean likelihood.
    ]{\includegraphics[scale = 0.25]{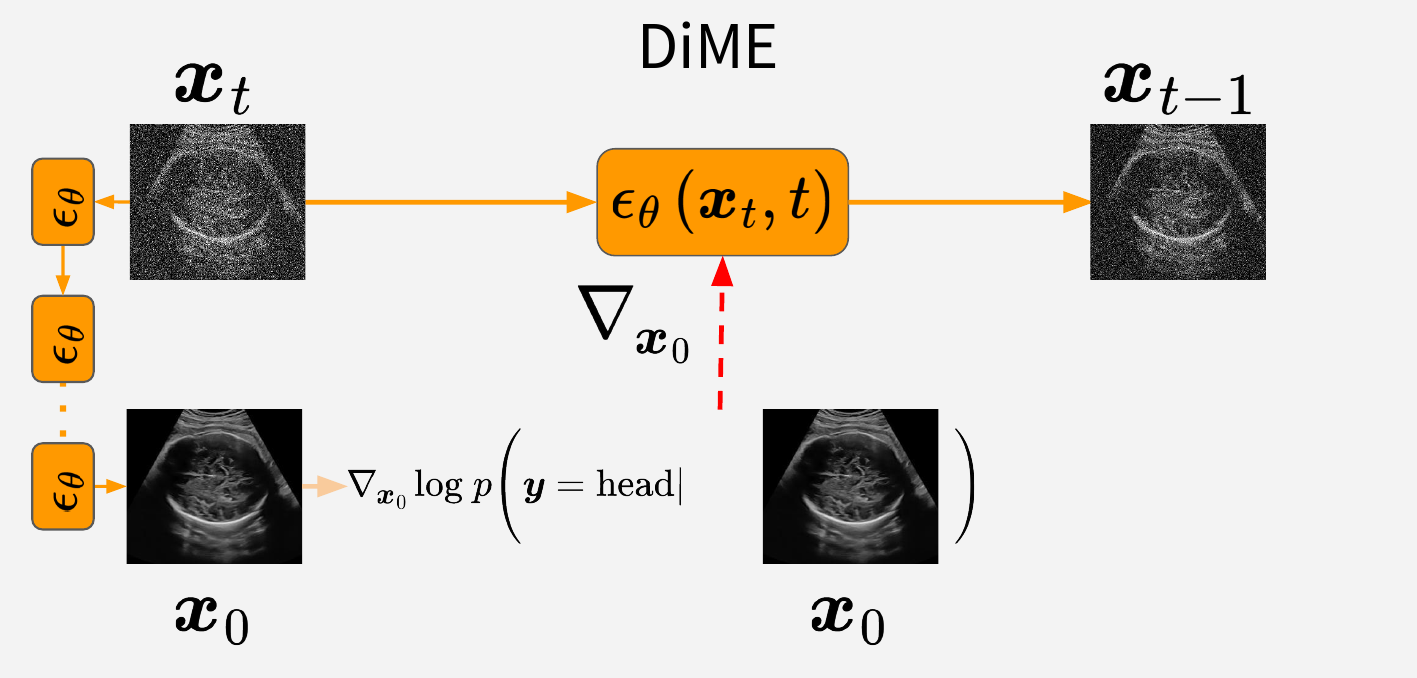}} \\ \vspace{0.1px}
	\subfloat[\scriptsize Uses Tweedie’s formula to predict the clean image in a single step and backpropagates gradient trough the diffusion model.]{\includegraphics[scale = 0.25]{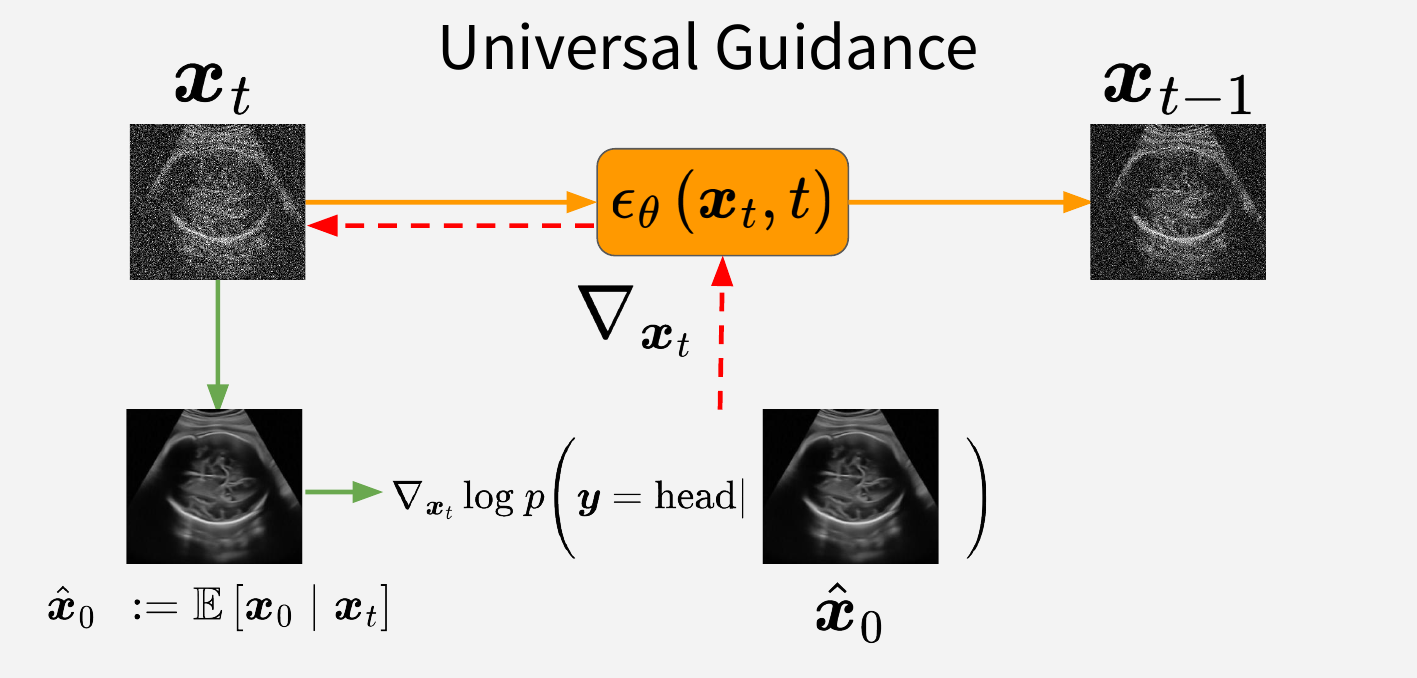}} \hspace{0.1px} 
	\subfloat[\scriptsize We estimate gradients directly with respect to the one-step predition, avoiding both inner loops and heavy backpropagation.]{\includegraphics[scale = 0.25]{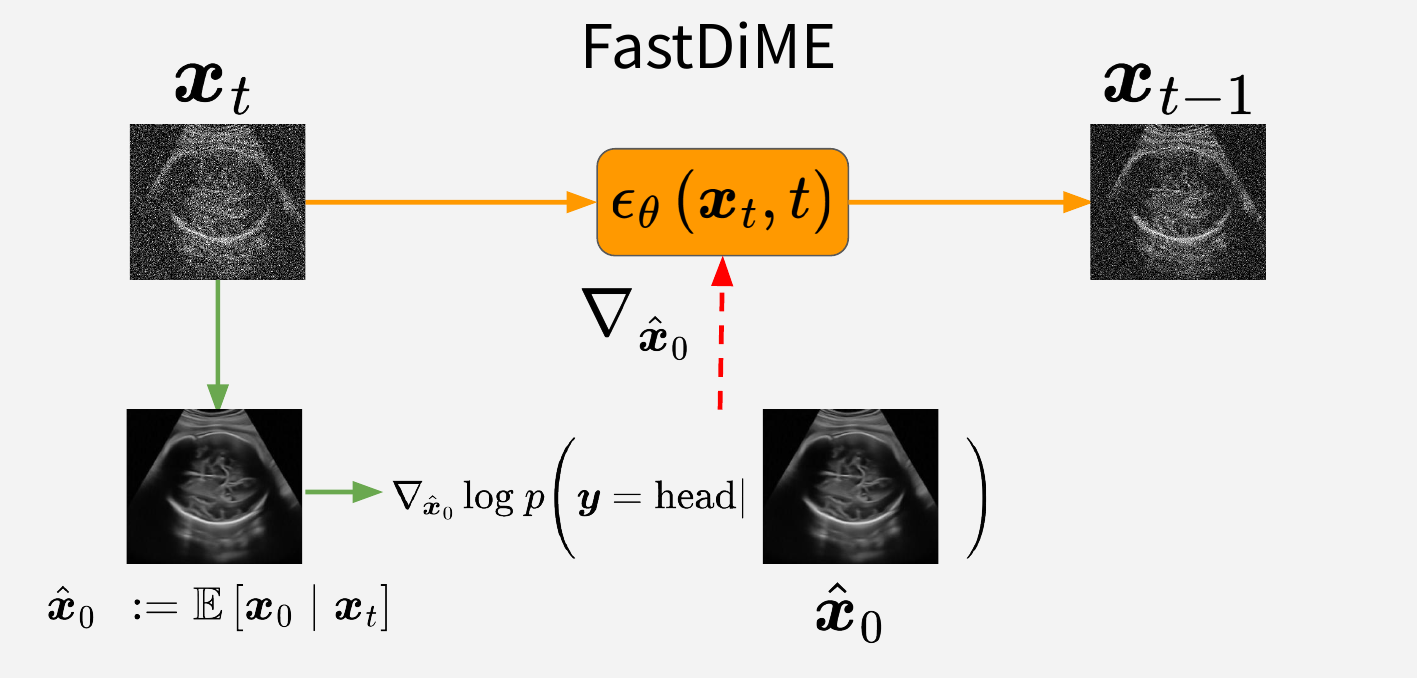}}

	\caption{Overview of different diffusion guidance approaches for controlling a diffusion model trained on standard fetal growth datasets, typically consisting of images of fetal head, abdomen, and femur. In this example, the condition is set to generate images of the head.}
 \label{fig:conditionalscore}
\end{figure}

Although standard guided diffusion~\cite{song2021scorebased,dhariwal2021diffusion,zhao2022egsde,liu2023more} enables conditional generation, it has two main drawbacks: 1) it requires separate training or fine-tuning of guidance models on \emph{noisy} inputs, preventing direct use of powerful off-the-shelf models such as pre-trained classifiers or segmentation models, and 2) in counterfactual explanation setups, the guidance term is ill-defined as the \emph{target classifier} is trained only on \emph{clean} images. To address this, several surrogates approximate the conditional score function~\cite{jeanneret2022diffusion,chung2023diffusion,yu2023freedom}. For instance, DiME~\cite{jeanneret2022diffusion} runs an expensive nested loop of the unconditional process to obtain a clean image at each time step and evaluates the clean likelihood to estimate gradients. Other works~\cite{li2022upainting,chung2023diffusion,bansal2023universal,yu2023freedom} obtain a one-step approximation of the clean image using Tweedie’s formula~\cite{efron2011tweedie}, which allows for universal guidance, but requires backpropagation through the diffusion model, which is computationally and memory intensive. In Chapter~\ref{sec:paperA2}, we present FastDiME~\cite{weng2024fast}, which relaxes the approximation by estimating gradients with respect to the one-step denoised image instead of the noisy one. Figure~\ref{fig:conditionalscore} illustrates these approaches for guided diffusion, using a fetal ultrasound example.

Assuming that the noisy log likelihood can be accessed by a time-dependent differentiable loss function $L(x_t, y)$, Equation~\ref{eq:bayesianinfer} can be interpreted as a gradient descent step that minimizes the guidance loss function: 

\begin{equation}
x_{t-1} \;\leftarrow\; x'_{t-1} \;-\; \lambda \,\nabla_{x_t} L(x_t, y),
\label{eq:diffsgd}
\end{equation}

where $\lambda$ is a fixed or time-dependent step size, which scales the guided gradients. In other words, given a noisy $x_t$, a denoised $x'_{t-1}$ is first sampled unconditionally with the diffusion model, and then it is updated using the gradients of the loss $L(x_t, y)$ with respect to $x_t$. Dhariwal and Nichol~\cite{dhariwal2021diffusion} showed that, in Gaussian DDPMs, the update step of Equation~\ref{eq:diffsgd} corresponds to sampling

\begin{equation}
x_{t-1} \;\sim\; \mathcal{N}\!\bigl(\mu_{\theta}(x_t)\;-\;  \lambda \Sigma_{\theta}(x_t)\, \nabla_{x_t}L(x_t, y)\;,\;\Sigma_{\theta}(x_t)\bigr),
\label{eq:guideddiffuosn}
\end{equation}

where $\mu_{\theta}(x_t)$ is computed  using Equation~\ref{eq:diffmu}, and $\Sigma_{\theta}(x_t)$ is learned or predefined. In effect, conditional sampling in DDPMs reduces to shifting the unconditional mean by a scaled guidance gradient.

DiME~\cite{jeanneretA2022diffusion,jeanneret2022diffusion,jeanneret2024diffusion} is the first method to adapt classifier guidance for DDPMs in the context of \emph{counterfactual explanations}. In this setup, the original image is corrupted up to a limited level of noise, $1\leq \tau \leq T$, using the forward process (Equation~\ref{eq:diffusion_kernel}) and then guided diffusion (Equation~\ref{eq:guideddiffuosn}) steers the reverse process towards the desired class $y$. Specifically, at \emph{each} time step $t$, DiME runs the whole unconditional DDPM reverse process (Equation~\ref{eq:reverse}) in a nested loop, i.e,   $ x_t \rightarrow x_{t-1} \rightarrow \dots \rightarrow x_0 $
generating a fully denoised image on which the loss function of the clean target classifier can be evaluated, i.e, $L(x_{0} ; y)$ (Figure~\ref{fig:conditionalscore}(b)). Despite the stochastic nature of the generated clean image, DiME evaluates the loss on a single realization, allowing for diversity in the final generations.  However, obtaining the gradient with respect to the original noisy input $x_t$ requires backpropagating throughout every step:

\begin{equation}
\nabla_{x_t}L(x_{t}, y)
= \nabla_{x_{0}}L(x_{0}, y) \,\frac{\partial x_{0}}{\partial x_t},
\quad\quad
\frac{\partial x_{0}}{\partial x_t}
= \prod_{s=1}^t \frac{\partial x_{s-1}}{\partial x_s},
\end{equation}

where $\frac{\partial x_0}{\partial x_t}$ requires retaining Jacobian informaiton throughout the diffusion process. Handling Jacobians $\frac{\partial x_{s-1}}{\partial x_s}$ across all timesteps is prohibitively expensive in both memory and computation. For this reason, Jeanneret et al.~\cite{jeanneret2022diffusion}, simply rely on the single-step forward process (Equation~\ref{eq:diffusion_kernel}), treating noise $\epsilon$ as constant such that $\frac{\partial x_0}{\partial x_t}
\;\approx\;
\sqrt{\bar\alpha_t}^{-1}\,I$, where $I$ is the identity matrix, resulting in the DiME gradient approximation: $\nabla_{x_t}L(x_{t}, y)  \;\approx\; \sqrt{\bar\alpha_t}^{-1}\;\nabla_{x_{0}}L\bigl(x_{0}, y\bigr).$ Although approximating the full Jacobian with a single-step scalar avoids prohibitively high memory costs, it does not remove the need for a nested loop over the entire reverse process at each timestep $t$. 

As a result, DiME remains computationally expensive, with an overall $\mathcal{O}(T^2)$ quadratic time complexity, where $T$ is the number of diffusion steps, making it slow for large-scale applications.  Following DiME, Bedel and {\c{C}}ukur~\cite{bedel2024dreamr} use a deterministic DDIM sampling to obtain $x_0$ in each step, reducing the number of iterations in the inner loop. Earlier, Wallace et al.~\cite{wallace2023end} had proposed direct end-to-end optimization that enables use of off-the-shelf classifiers trained on clean images for guidance, using an invertible diffusion process~\cite{wallace2023edict} to recover $x_0$ and backpropagate through the full trajectory, with time complexity $\mathcal{O}(mT)$ where $m$ is the number of optimization steps, typically similar to $T$.

A more efficient solution to obtain a clean image $x_{0}$ corresponding to intermediate noisy $x_t$ relies on the field of denoising~\cite{stein1981estimation,raphan2011least,kim2021noise2score,bigdeli2023learning}. Chung et al.~\cite{chung2023diffusion} provided an approximation from
the Tweedie's formula~\cite{efron2011tweedie} as follows

\begin{equation}
\hat{x}_{0} := \mathbb{E}[\,x_0 \mid x_t\,] =  \frac{x_t - \sqrt{1 - \bar{\alpha_t}}\,\epsilon_\theta(x_t, t)}{\sqrt{\bar{\alpha_t}}},
\label{eq:fastdime_x0hat}
\end{equation}

where $\epsilon_\theta(x_t, t)$ is a trained denoiser. Equivalently, solving Equation~\ref{eq:diffusion_kernel} for $x_0$ and using the trained denoiser to estimate the true noise gives a one-step coarse estimate at the end of the generative trajectory. 

\begin{figure}[t]
	\centering
	\subfloat[\scriptsize Chaotic Stage ($t: T \rightarrow 0.7 T $)]{\includegraphics[scale = 0.30]{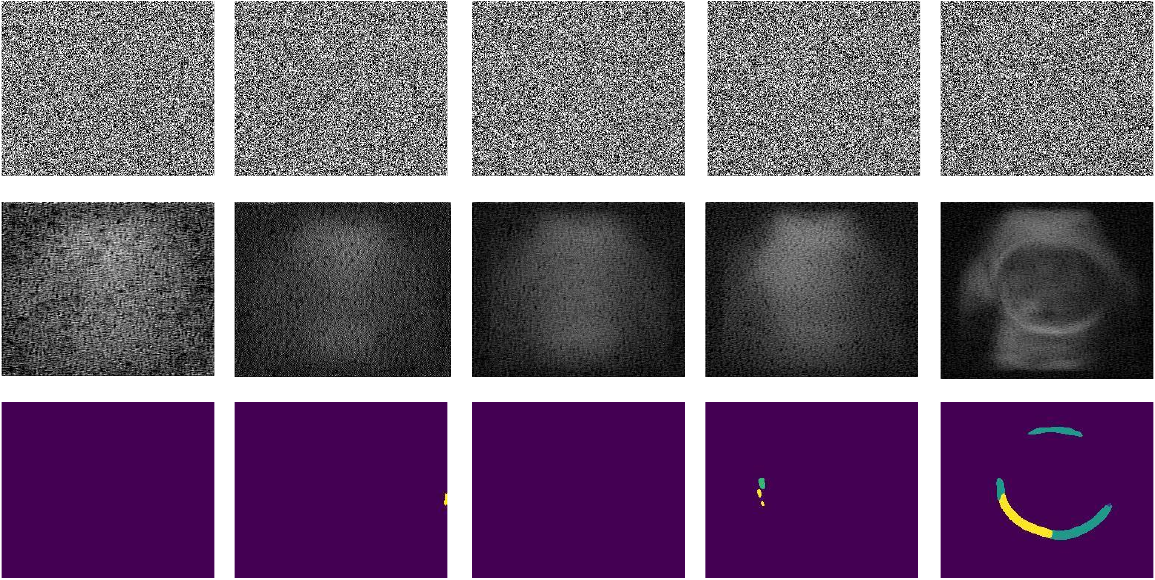}} \vspace{0.1px}
	\subfloat[\scriptsize Semantic Stage ($t: 0.7 T \rightarrow 0.3 T$)]{\includegraphics[scale = 0.304]{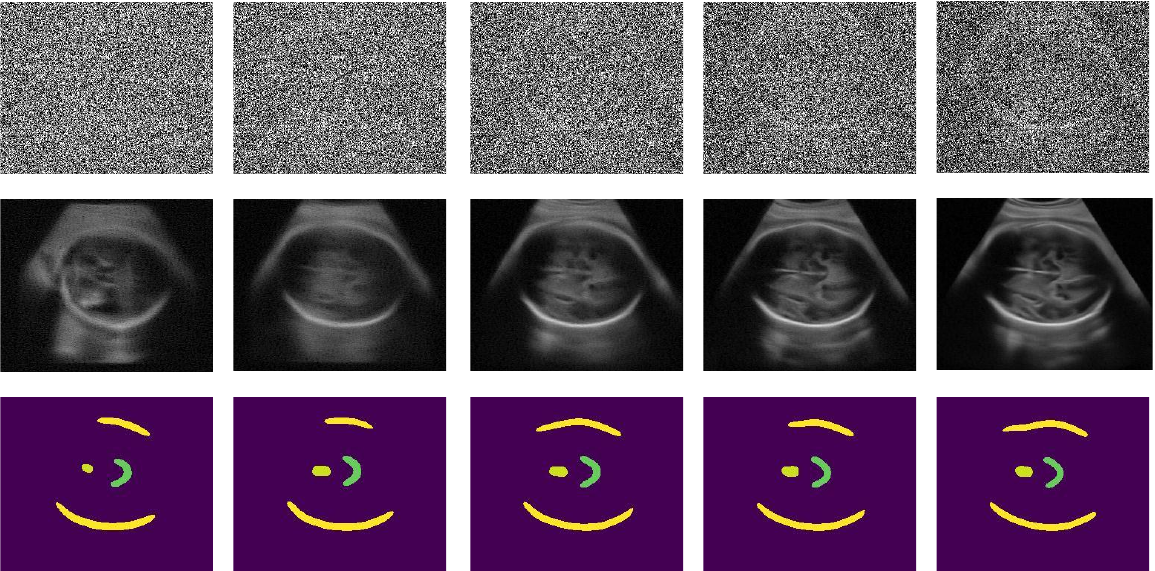}} \\ \vspace{0.1px}
	\subfloat[\scriptsize Refinement Stage ($t: 0.3 T \rightarrow 0$)]{\includegraphics[scale = 0.30]{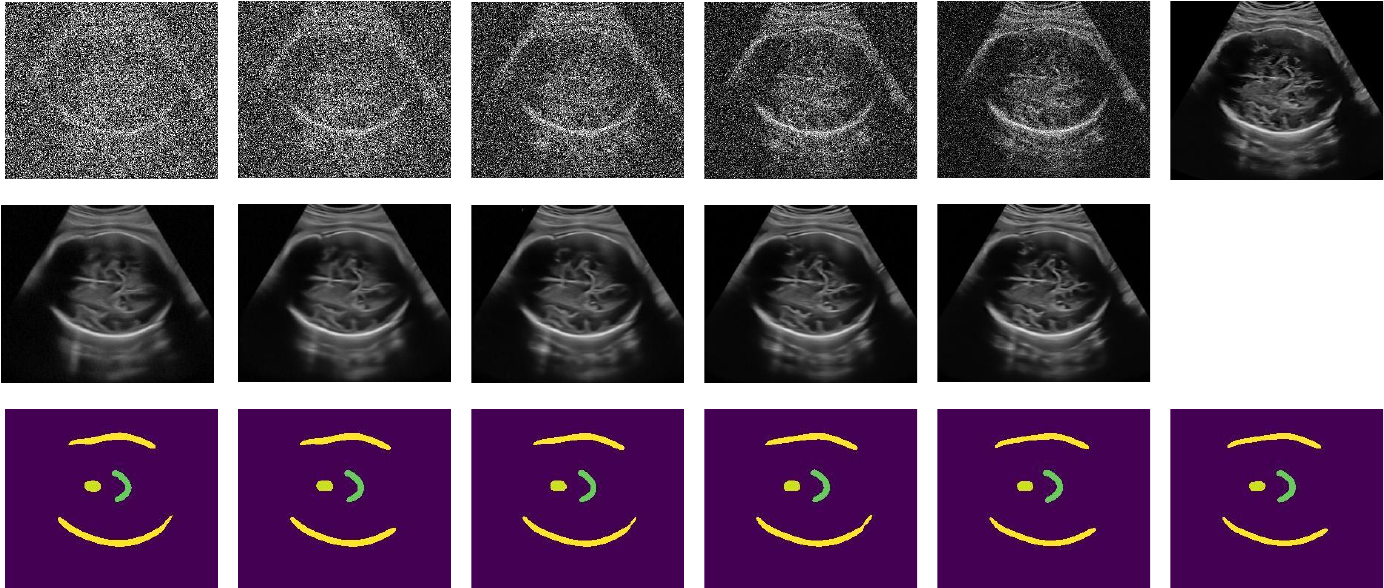}}
	\caption{(a), (b) and (c): Unconditional generation (top rows) across time steps, the corresponding estimations $\hat{x}_0$ (middle rows), and segmentation maps predicted given $\hat{x}_0$ from a model trained on clean images (bottom rows).
    In the chaotic stage, one-step predictions (middle row) are unreliable. In the semantic stage, semantic structures emerge (middle/bottom rows). In the refinement stage, one-step prediction converges to the clean image (top/middle rows).}
 \label{fig:stages}
\end{figure}

Yu et al.~\cite{yu2023freedom} identify three distinct phases: the \emph{chaotic stage} at early time steps, the \emph{semantic stage} at middle time steps, and the \emph{refinement stage} at late time steps, emphasizing the need for control during the middle stage when generating new images from scratch. Figure~\ref{fig:stages} illustrates how one-step prediction evolves across the reverse diffusion process for a fetal head ultrasound example.  In the chaotic stage, $x_t$ is dominated by noise, and the corresponding $\hat{x}_0$ is extremely unstable with no meaningful content. As $t$ decreases, the process enters the semantic stage, where global anatomical structures, such as the outline of the fetal head, begin to emerge, as reflected in the predicted segmentation maps by a model trained on clean images. Finally, in the refinement stage, residual noise is minimal, and $\hat{x}_0$ closely matches the final clean image $x_0$, capturing fine details and sharp boundaries in both the image and the predicted map.

Chung et al.~\cite{chung2023diffusion} proposed to approximate the second term in Equation~\ref{eq:bayesianinfer} via factorization, which yields $L(x_t,y) \approx \mathbb{E}_{p(x_{0} | x_{t})}[L (x_{0}, y)]$.  This is intuitive as a small time-dependent loss for condition $y$ implies that the clean $x_0$ corresponding to $x_t$ should also incur a small loss, particularly towards late phases when the noise level in $x_t$ is low~\cite{yu2023freedom}. By pushing the expectation inside the loss function, Equation~\ref{eq:fastdime_x0hat} provides a tractable proxy for the time-dependent loss in Equation~\ref{eq:diffsgd}. The loss defined on clean data can be evaluated simply as $L(\hat{x}_{0},y)$, which serves as a point estimate of the true loss, and its gradient with respect to the noisy input provides an effective approximation

\begin{equation}
\nabla_{x_t}L(x_{t}, y)  \;\approx\; \nabla_{x_{t}}L\bigl(\hat{x}_{0},y\bigr).  
\label{eq:dps}
\end{equation}

At each step $t$ of the process, we can steer the generation using Equation~\ref{eq:diffsgd} towards a condition $y$, where $\hat{x}_{0}$ can be efficiently estimated with Equation~\ref{eq:fastdime_x0hat}. 

This approach established a universal, training-free guidance framework for diffusion models that has fueled a wide spectrum of applications. Chung et al.~\cite{chung2023diffusion} applied efficient diffusion posterior sampling to linear inverse problems, while in parallel, Li et al.~\cite{li2022upainting} came up with a similar solution for cross-modal guidance in text-to-image generation. Song et al.~\cite{song2023loss} demonstrated its effectiveness with arbitrary guidance losses for plug-and-play controllable generation.  Other training-free methods~\cite{bansal2023universal,yu2023freedom} leveraged off-the-shelf pretrained networks such as face detectors and segmentation models to steer generation without any fine-tuning. In parallel, this principle has driven controllable human motion synthesis with diffusion models, including Guided Motion Diffusion (GMD)~\cite{karunratanakul2023guided,geng2024motion,song2023loss}. All of these techniques rely on the same gradient approximation of Equation \ref{eq:dps}, yet each one introduces its tailored strategies and heuristics, such as interpolation between noisy and one-step denoised images~\cite{li2022upainting}, time-traveling~\cite{lugmayr2022repaint,yu2023freedom}, or backward guidance~\cite{bansal2023universal}.

We observed that in the context of \emph{counterfactual explanations}, where initial noise levels are small to retain the main content of the original image and guidance is typically applied during the \emph{refinement stage}, one-step predictions provide an efficient and reliable approximation of the clean image (Figure~\ref{fig:stages}). In Chapeters~\ref{sec:paperA2} and~\ref{sec:paperB2}, we implemented Equation~\ref{eq:dps} for the guidance term as a baseline. Although this, compared to DiME, reduces to a linear complexity $\mathcal{O}(T)$, it still requires backpropagation through the diffusion model, which is both time-consuming and memory-intensive. By the chain rule, we can write

\begin{equation}
\nabla_{x_{t}}L\bigl(\hat{x}_{0},y\bigr) = \nabla_{\hat{x}_{0}}L(\hat{x}_{0}, y) \,\frac{\partial \hat{x}_{0}}{\partial x_t},
\end{equation}

where the Jacobian $\frac{\partial \hat{x}_{0}}{\partial x_t}$ requires backpropagation trough the denoiser, i.e, $\frac{\partial \epsilon_\theta(x_t, t)}{\partial x_t}$ (Equation~\ref{eq:fastdime_x0hat}), which is performed using automatic differentiation. To reduce both computation cost and memory, we further relax the approximation

\begin{equation}
\nabla_{x_{t}}L\bigl(\hat{x}_{0},y\bigr) \approx \sqrt{\bar\alpha_t}^{-1}\ \nabla_{\hat{x}_{0}}L(\hat{x}_{0}, y),
\label{eq:fastdimeapprox}
\end{equation}

using Equation~\ref {eq:diffusion_kernel} and avoiding backpropagation through the denoiser. This is motivated by the fact that, as noise decreases ($t \rightarrow 0$), the one-step approximation asymptotically converges to the clean image, as illustrated in Figure~\ref{fig:stages}. Thus, under the mild smoothness assumption on the guidance loss function, their gradients also converge. Compared to DiME, which uses an expensive nested loop to get a clean image at each step ($\mathcal{O}(T^2)$), which can lead to noisy gradients, we use the expected, one-step denoised image ($\mathcal{O}(T)$), that is, the average solution of DiME, which leads to more stable convergence. 

Independently, He and Murata et al.\cite{he2024manifold} adopt the linear subspace manifold hypothesis and Gaussian annulus theorem~\cite{blum2020foundations}, under which at each diffusion step noisy data probabilistically concentrate on intermediate manifolds with the same ``shell'' geometric structure as the clean data manifold~\cite{chung2022improving,chung2024decomposed}, to show that $\nabla_{x_{t}}L\bigl(\hat{x}_{0}, y\bigr)$ and $ \nabla_{\hat{x}_{0}}L(\hat{x}_{0}, y)$ yield similar guidance as the noise decreases. Their focus on pure generation means that one-step estimates at early chaotic and semantic stages can have a detrimental effect on the evaluation of the clean loss, as shown in Figure~\ref{fig:stages} and discussed by Wallace et al.~\cite{wallace2023end}, which could lead to the generation of unrealistic images. Thus, they project the gradient of the one-step denoised image onto the tangent space of the clean manifold using a well-trained autoencoder, thereby preserving fidelity to the clean manifold at the expense of additional computational and memory overhead.

In Chapter~\ref{sec:paperA2}, motivated by the need for localized edits, we couple guided diffusion with mask-based inpainting to achieve class-conditioned counterfactual inpainting. In particular, inspired by ACE~\cite{jeanneret2023adversarial}, which uses RePaint~\cite{lugmayr2022repaint} for region-constrained counterfactuals, we employ class-conditional inpainting to restrict counterfactual changes to the most discrepant region between the input and the counterfactual. Concretely, we can compute a mask either on the fly by thresholding the difference between the original clean image and the one-step denoised counterfactual at each step (Equation~\ref{eq:fastdime_x0hat}) or between the final counterfactual, enabling different self-optimized masking schemes for inpainting (Equation~\ref{eq:inpaint}). Our masks are classifier-dependent, ensuring that the explanation reflects the target model’s behavior, while different from ACE, by applying efficient guided diffusion (Equation~\ref {eq:fastdimeapprox}), we explicitly enforce counterfactual validity. As we share a common goal for imputation-aware classifier guidance with GMD~\cite{karunratanakul2023guided}, which requires backpropagation through the denoiser (Equation~\ref{eq:dps}) and originally uses fixed masks as input, we introduce and evaluate it in the context of counterfactual explanations. In contrast, in Chapter~\ref{sec:paperB2}, we target \emph{global} rather than localized changes, since improving fetal ultrasound quality typically requires global adjustments, and we therefore discard mask-based inpainting and adopt an iterative guidance procedure.

\subsection{Controllable Generation}
\label{sec:control}

Apart from guided diffusion, several alternatives have been proposed for controllable image editing with diffusion models. Classifier-free guidance~\cite{ho2021classifier} trains the denoiser with and without a condition, e.g., text or class label embeddings, and, at sampling, combines the conditional and unconditional predictions to amplify adherence to the condition. This approach forms the basis of modern text-to-image systems such as GLIDE~\cite{nichol2022glide}, Stable Diffusion~\cite{rombach2022high}, and Imagen~\cite{saharia2022photorealistic}, and it enables text-guided editing methods, e.g., textual inversion~\cite{mokady2023null} and prompt-to-prompt~\cite{hertz2023prompttoprompt}. ControlNet~\cite{zhang2023adding} augments a frozen diffusion model with a trainable control branch conditioned on structural signals such as edges, pose, or semantic maps, guiding generation under external conditions while preserving the base prior. Concept sliders~\cite{gandikota2024concept} enable precise attribute control by training lightweight, LoRA~\cite{hu2022lora} adaptors that define interpretable directions in parameter space where each direction is exposed as a continuous slider at inference. Diffusion self-guidance~\cite{epstein2023diffusion} provides a training-free control signal by steering sampling with the model’s own attention and internal activations, enabling precise manipulations of object position, size, and appearance without external classifiers or fine-tuning. 

While all these approaches are effective for diffusion-based image editing, their direct use for \emph{counterfactual explanations} is not straightforward since their conditioning signals are decoupled from the target classifier, i.e., the predictor we seek to explain. In contrast, guided diffusion provides a natural way to solve the counterfactual optimization problem defined in Equation~\ref{eq:optproblemz} by aligning the reverse process with the counterfactual objective at each step. In this thesis, we focus on adapting guided diffusion, as discussed in Chapter~\ref{sec:guideddiffusion}, to steer generation toward the desired label while encouraging samples to remain close to the data manifold and consistent with the desiderata discussed in Chapter~\ref{sec:desiterata}.

%% file: chapters/ContributionA.tex
\chapter{Contribution A: Methods for Counterfactual Explanations}
\label{sec:chapterA}

In this Chapter, we introduce novel methods for counterfactual explanations. In Chapter~\ref{sec:paperA1}, we propose generating counterfactual explanations through Riemannian latent space traversal by introducing a Riemannian geometry in the latent space induced by a well-calibrated stochastic decoder. Our approach allows us to obtain robust counterfactual trajectories with high fidelity, as demonstrated by our experiments in real-world tabular datasets. In Chapter~\ref{sec:paperA2}, we introduce an efficient diffusion-based method for region-constrained visual counterfactual explanations, with significant inference speed-up at comparable image quality to state-of-the-art. We further demonstrate how our method can be used for generating counterfactuals with and without suspected shortcuts across different medical imaging datasets and benchmarks, and introduce a pipeline to detect shortcut learning in practice.

\newpage
\section{Contribution A.1: Counterfactual Explanations via Riemannian Latent Space Traversal}
\label{sec:paperA1}

\underline{Paraskevas Pegios}, Aasa Feragen, Andreas Abildtrup Hansen, and Georgios Arvanitidis; \textbf{``Counterfactual Explanations via Riemannian Latent Space Traversal''}, in Proceedings of the 4th (2025) and 3rd (2024) \texttt{NeurIPS} Workshops on Symmetry and Geometry in Neural Representations, 2026~\cite{pmlr-v282-pegios26a}

\textbf{Abstract} \\
The adoption of increasingly complex deep models has fueled an urgent need for insight into how these models make predictions. Counterfactual explanations form a powerful tool for providing actionable explanations to practitioners. Previously, counterfactual explanation methods have been designed by traversing the latent space of generative models. Yet, these latent spaces are usually greatly simplified, with most of the data distribution complexity contained in the decoder rather than the latent embedding. Thus, traversing the latent space naively without taking the nonlinear decoder into account can lead to unnatural counterfactual trajectories. We introduce counterfactual explanations obtained using a Riemannian metric pulled back via the decoder and the classifier under scrutiny. This metric encodes information about the complex geometric structure of the data and the learned representation, enabling us to obtain robust counterfactual trajectories with high fidelity, as demonstrated by our experiments in real-world tabular datasets.

{\texttt{OpenReview paper: \url{https://openreview.net/forum?id=wskfAkRK8M}}}

{\texttt{Proceedings: \url{https://proceedings.mlr.press/v282/pegios26a.html}}

\newpage
\section{Contribution A.2: Fast Diffusion-Based Counterfactuals for Shortcut Removal and Generation}
\label{sec:paperA2}

Nina Weng*, \underline{Paraskevas Pegios}*, Eike Petersen, Aasa Feragen, and Siavash Bigdeli; \textbf{``Fast Diffusion-Based Counterfactuals for Shortcut Removal and Generation''}, in European Conference on Computer Vision (\texttt{ECCV}), 2024~\cite{weng2024fast}

\textbf{ECCV 2024 Oral}, \textbf{Top 2.3\%} \\ \underline{*shared first authorship -- equal contribution} 

\textbf{Abstract} \\
Shortcut learning is when a model -- e.g. a cardiac disease classifier -- exploits correlations between the target label and a spurious shortcut feature, e.g. a pacemaker, to predict the target label based on the shortcut rather than real discriminative features. This is common in medical imaging, where treatment and clinical annotations correlate with disease labels, making them easy shortcuts to predict disease. We propose a novel detection and quantification of the impact of potential shortcut features via a fast diffusion-based counterfactual image generation that can synthetically remove or add shortcuts. Via a novel self-optimized masking scheme we spatially limit the changes made with no extra inference step, encouraging the removal of spatially constrained shortcut features while ensuring that the shortcut-free counterfactuals preserve their remaining image features to a high degree. Using these, we assess how shortcut features influence model predictions.
This is enabled by our second contribution: An efficient diffusion-based counterfactual explanation method with significant inference speed-up at comparable image quality as state-of-the-art. We confirm this on two large chest X-ray datasets, a skin lesion dataset, and CelebA. Our code is publicly available at https://fastdime.compute.dtu.dk.

{\texttt{DOI: \url{https://doi.org/10.1007/978-3-031-73016-0\_20}}}

{\texttt{ECCV open access paper: \\ \url{https://www.ecva.net/papers/eccv\_2024/papers\_ECCV/papers/11674.pdf}}}

{\texttt{ECCV open access supplementary material: \\ \url{https://www.ecva.net/papers/eccv_2024/papers_ECCV/papers/11674-supp.pdf}}
}

%% file: chapters/ContributionB.tex
\chapter{Contribution B: Diffusion Models for Fetal Ultrasound Image Analysis}
\label{sec:chapterB}

In this Chapter, we present generative AI applications for fetal ultrasound image analysis using diffusion models. In Chapter~\ref{sec:paperB1}, we frame fetal brain anomaly detection as an unsupervised problem to address scarce abnormal data, using diffusion-based reconstruction. We provide the first study of different noise types for fetal ultrasound and a noise-agnostic, inpainting-based framework. Our approach matches supervised baselines in a challenging clinical dataset across common anomalies without assuming prior knowledge of specific anomaly types. In Chapter~\ref{sec:paperB2}, we propose a diffusion-based iterative approach for counterfactual generation and demonstrate its effectiveness to generate realistic, high-quality standard planes from low-quality non-standard ones. While rooted in explainable AI, our approach has potential applications beyond model explainability by enabling impactful generative AI applications such as personalized clinical training and computer-assisted plane acquisition.

\newpage
\section{Contribution B.1: Unsupervised Detection of Fetal Brain Anomalies Using Denoising Diffusion Models}
\label{sec:paperB1}

Markus Ditlev Sjøgren Olsen, Jakob Ambsdorf, Manxi Lin, Caroline Taksøe Vester, Morten Bo Søndergaard Svendsen, Anders Nymark Christensen, Mads Nielsen, Martin Tolsgaard, Aasa Feragen, and~\underline{Paraskevas Pegios}; \textbf{``Unsupervised Detection of Fetal Brain Anomalies using Denoising Diffusion Models''}, in International Workshop on Advances in Simplifying Medical Ultrasound (\texttt{ASMUS}), \texttt{MICCAI} Workshop, 2024~\cite{olsen2024unsupervised}

\textbf{Best Poster Award}

\textbf{Abstract} \\
Congenital malformations of the brain are among the most common fetal abnormalities that impact fetal development. Previous anomaly detection methods on ultrasound images are based on supervised learning, rely on manual annotations, and risk missing underrepresented categories. In this work, we frame fetal brain anomaly detection as an unsupervised task using diffusion models. To this end, we employ an inpainting-based Noise Agnostic Anomaly Detection approach that identifies the abnormality using diffusion-reconstructed fetal brain images from multiple noise levels. Our approach only requires normal fetal brain ultrasound images for training, addressing the limited availability of abnormal data. Our experiments on a real-world clinical dataset show the potential of using unsupervised methods for fetal brain anomaly detection. Additionally, we comprehensively evaluate how different noise types affect diffusion models in the fetal anomaly detection domain.

{\texttt{DOI: \url{https://doi.org/10.1007/978-3-031-73647-6\_20}}}

{\texttt{Preprint paper: \url{https://arxiv.org/pdf/2408.03654}}}

\newpage
\section{Contribution B.2: Diffusion-based iterative counterfactual explanations for fetal ultrasound image quality assessment}
\label{sec:paperB2}

\underline{Paraskevas Pegios}, Manxi Lin, Nina Weng, Morten Bo Søndergaard Svendsen, Zahra Bashir, Siavash Bigdeli, Anders Nymark Christensen, Martin Tolsgaard, and Aasa Feragen;  \textbf{``Diffusion-based Iterative Counterfactual Explanations for Fetal Ultrasound Image Quality Assessment''}, in International Workshop on Advances in Simplifying Medical Ultrasound (\texttt{ASMUS}), \texttt{MICCAI} Workshop, 2025~\cite{pegios2024diffusion}

\textbf{Abstract} \\
Obstetric ultrasound image quality is crucial for accurate diagnosis and monitoring of fetal health. However, acquiring high-quality standard planes is difficult, influenced by the sonographer’s expertise and factors like the maternal BMI or fetus dynamics. In this work, we explore diffusion-based counterfactual explainable AI to generate realistic, high-quality standard planes from low-quality non-standard ones. Through quantitative and qualitative evaluation, we demonstrate the effectiveness of our approach in generating plausible counterfactuals of increased quality. This shows future promise for enhancing training of clinicians by providing visual feedback and potentially improving standard plane quality and acquisition for downstream diagnosis and monitoring.

{\texttt{DOI: \url{https://doi.org/10.1007/978-3-032-06329-8\_17}}}

{\texttt{Preprint paper: \url{https://arxiv.org/pdf/2403.08700}}}

%% file: chapters/ContributionC.tex
\chapter{Contribution C: Enhancing Model Explainability for Detecting High-Risk Pregnancies}
\label{sec:chapterC}

In this Chapter, we focus on enhancing model explainability for detecting high-risk pregnancies with particular focus on spontaneous preterm deliveries. In Chapter~\ref{sec:paperC1}, we evaluate clinican and machine learning baselines for predicting spontaneous preterm births from transvaginal ultrasound and introduce a deep learning method that leverages cervical shape and spatial information, outperforming prior approaches, and offering improved explainability. In Chapter~\ref{sec:paperC2}, we report the first large-scale multicenter analysis demonstrating that our model is more sensitive than the clinical standard in identifying high-risk pregnancies for spontaneous preterm birth across multiple patient characteristics, hospital sites, and ultrasound machines, with strong performance at earlier gestational ages, which allows for timely clinical interventions.
  
\newpage
\section{Contribution C.1: Leveraging Shape and Spatial Information for Spontaneous Preterm Birth Prediction}
\label{sec:paperC1}

\underline{Paraskevas Pegios}, Emilie Pi Fogtmann Sejer, Manxi Lin, Zahra Bashir, Morten Bo Søndergaard Svendsen, Mads Nielsen, Eike Petersen, Anders Nymark Christensen, Martin Tolsgaard, and Aasa Feragen; \textbf{``Leveraging Shape and Spatial Information for Spontaneous Preterm Birth Prediction''},  in International Workshop on Advances in Simplifying Medical Ultrasound (\texttt{ASMUS}), \texttt{MICCAI} Workshop, 2023~\cite{pegios2023leveraging}

\textbf{Best Paper Honorable Mention Award}

\textbf{Abstract} \\
Spontaneous preterm birth prediction from transvaginal ultrasound images is a challenging task of profound interest in gynecological obstetrics. Existing works are often validated on small datasets and may lack validation of model calibration and interpretation. In this paper, we present a comprehensive study of methods for predicting preterm birth from transvaginal ultrasound using a large clinical dataset. We propose a shape- and spatially-aware network that leverages segmentation predictions and pixel spacing information as additional input to enhance predictions. Our model demonstrates competitive performance on our benchmark, providing additional interpretation and achieving the highest performance across both clinical and machine learning baselines. Through our evaluation, we provide additional insights which we hope may lead to more accurate predictions of preterm births going forwards.

{\texttt{DOI: \url{https://doi.org/10.1007/978-3-031-44521-7\_6}}}

{\texttt{Open access paper: \\ \url{https://drive.google.com/file/d/1QEAJKIjnuijkigwLYTDKcwmBNACTJS-S/view}}}

\newpage
\section{Contribution C.2: The Combined Use of Cervical Ultrasound and Deep Learning Improves the Detection of Patients at Risk for Spontaneous Preterm Delivery}
\label{sec:paperC2}

Emilie Pi Fogtmann Sejer, \underline{Paraskevas Pegios}, Manxi Lin, Zarha Bashir, C.B. Wulffa, Anders Nymark Christensen, Mads Nielsen, Aaasa Feragen, and Martin  Tolsgaard; \textbf{``The Combined Use of Cervical Ultrasound and Deep Learning Improves the Detection of Patients at Risk for Spontaneous Preterm Delivery''}, in American Journal of Obstetrics and Gynecology (\texttt{AJOG}), 2025~\cite{sejer2025combined}

\textbf{Abstract} \\
\emph{Background.} Preterm birth is the leading cause of neonatal mortality and morbidity. While ultrasound-based cervical length measurement is the current standard for predicting preterm birth, its performance is limited. Artificial intelligence has shown potential in ultrasound analysis, yet few small-scale studies have evaluated its use for predicting preterm birth. \\
\emph{Objective.}  
To develop and validate an artificial intelligence model for spontaneous preterm birth prediction from cervical ultrasound images and compare its performance to cervical length. \\ 
\emph{Study design.}  
In this multicenter study, we developed a deep learning–based artificial intelligence model using data from women who underwent cervical ultrasound scans as part of antenatal care between 2008 and 2018 in Denmark. Indications for ultrasound were not systematically recorded, and scans were likely performed due to risk factors or symptoms of preterm labor. We compared the performance of the artificial intelligence model with cervical length measurement for spontaneous preterm birth prediction by assessing the area under the curve, sensitivity, specificity, and likelihood ratios. Subgroup analyses evaluated model performance across baseline characteristics, and saliency heat maps identified anatomical features that influenced artificial intelligence model predictions the most.\\ 
\emph{Results.}   
The final dataset included 4224 pregnancies and 7862 cervical ultrasound images, with 50\% resulting in spontaneous preterm birth. The artificial intelligence model surpassed cervical length for predicting spontaneous preterm birth before 37 weeks with a sensitivity of 0.51 (95\% confidence interval, 0.50–0.53) versus 0.41 (0.39–0.42) at a fixed specificity at 0.85, P<0.001 and a higher area under the curve of 0.75 (0.74–0.76) versus 0.67 (0.66–0.68), P<0.001. For identifying late preterm births at 34 to 37 weeks, the artificial intelligence model had 36.6\% higher sensitivity than cervical length (0.47 versus 0.34, P<0.001). The artificial intelligence model achieved higher area under the curves across all subgroups, especially at earlier gestational ages. Saliency heat maps indicated that in 70\% of preterm birth cases, the artificial intelligence model focused on the inner lining of the lower uterine segment, suggesting it incorporates more data than cervical length alone.\\ 
\emph{Conclusion.}
To our knowledge, this is the first large-scale multicenter study demonstrating that artificial intelligence is more sensitive than cervical length measurement in identifying spontaneous preterm births across multiple characteristics, 19 hospital sites, and different ultrasound machines. The artificial intelligence model performs particularly well at earlier gestational ages, enabling more timely prophylactic interventions.

{\texttt{DOI:
\url{https://doi.org/10.1016/j.ajog.2025.09.012}}}

%% file: chapters/Conlusion.tex
\chapter{Final Remarks}
\label{seC:remarks}

In this Chapter, we discuss the thesis contributions, compare our methods and solutions with recent related works, and outline recommendations for potential future research. Contribution A, presented in Chapter~\ref{sec:chapterA}, introduces new methods for counterfactual explanations. We discuss how these methods, originally developed in other domains, can be applied or adapted to fetal ultrasound image analysis. In Contribution B, presented in Chapter~\ref{sec:chapterB}, we developed generative AI applications for fetal ultrasound based on diffusion models, including anomaly detection and counterfactual generation. Because evaluating the clinical utility of counterfactuals can be challenging, we discuss the need to design simple evaluation protocols that reflect performance on downstream clinical tasks. Contribution C, presented in Chapter~\ref{sec:chapterC}, advances the state-of-the-art for spontaneous preterm birth prediction. We discuss potential directions for future work.

\section{Discussion}

In Chapter~\ref{sec:paperA1}, we proposed \emph{generating counterfactual explanations via Riemannian latent space traversal}~\cite{pegios2024counterfactual}. We introduced a Riemannian geometry in the latent space, induced by a well-calibrated stochastic decoder, to respect the topology of the data manifold~\cite{arvanitidis2018latent}. We further explored a classifier-guided enhanced latent space Riemannian metric, which pulls back the Riemannian metric from the ambient space and captures the geometry of the learned hidden representation manifold induced by the classifier under observation. Our approach produces robust counterfactual trajectories with high fidelity, as demonstrated by our experiments on real-world tabular datasets commonly used by the counterfactual XAI community~\cite{pawelczyk2021carla}. In practice, our implementation relies on VAEs~\cite{kingma2013auto}, where providing reliable uncertainty estimates is challenging and typically remains feasible in low-dimensional spaces~\cite{arvanitidis2018latent,detlefsen2019reliable}. Although our work primarily serves as a proof-of-concept, the impact extends more broadly. For example, in maternal and fetal ultrasound image analysis~\cite{fiorentino2023review}, spontaneous preterm birth prediction models~\cite{wlodarczyk2021machine,akazawa2022prediction} are often built on tabular data that combine image-derived biomarkers, such as cervical length and uterocervical angle
~\cite{wlodarczyk2019estimation,luechathananon2021uterocervical,sepulveda2017second}, with patient information such as maternal age and pregnancy history~\cite{kyparissidis2024explainable}. Since the dimensionality of such data is relatively low, our method can be applied directly to explain individual predictions and potentially provide new clinical insights. Looking ahead, future methodological work may extend the proposed approach to high-dimensional image data using decoder ensembling~\cite{syrota2024decoder} or Laplacian autoencoders~\cite{miani2022laplacian} and inspire new counterfactual generation techniques for modern diffusion models, where understanding
Riemannian latent space geometry is an open area of research~\cite{park2023understanding,huang2022riemannian}.

In Chapter~\ref{sec:paperA2}, \emph{we introduced FastDiME}~\cite{weng2024fast}\emph{, a fast diffusion-based method for region-constrained counterfactual generation}. Prior methods, such as DiME~\cite{jeanneret2022diffusion,jeanneret2024diffusion}, are computationally expensive, while ACE~\cite{jeanneret2023adversarial} cannot guarantee validity. FastDiME overcomes key limitations of diffusion-based methods~\cite{vath2023diffusion} -- memory usage, computational cost, and validity -- through our effective gradient approximation, which significantly reduces memory and computational costs, and a self-optimized masking scheme that spatially constrains changes to localized regions via conditional inpainting. Unlike recent approaches that impose hard region constraints based on prior beliefs~\cite{sobieski2024rethinking,qiao2025counterfactual}, FastDiME depends on the model under observation and can expose data biases that can potentially drive model decisions. Beyond standard model-centric analysis, we demonstrated how FastDiME can support data-centric analysis by generating controlled counterfactual datasets, with and without suspected shortcuts, and a novel pipeline for detecting shortcut learning. Different from text-guided image editing methods introduced in parallel with our method, such as RadEdit~\cite{perez2024radedit}, which requires predefined masks for localized changes, FastDiME needs only coarse image-level shortcut labels to train a shortcut classifier and computes self-optimized masks on the fly during optimization. Similar to RadEdit~\cite{perez2024radedit}, we demonstrated our pipeline primarily on chest X-ray datasets, where disease classifiers may exploit spurious shortcuts such as support devices~\cite{degrave2021ai,jabbour2020deep}. 
A promising future application is in fetal ultrasound, where embedded text and calipers in ultrasound images may bias standard plane classifiers~\cite{mikolaj2023removing}. In practice, classic approaches such as Telea~\cite{telea2004image} perform on par with deep learning methods on removing thin calipers~\cite{mikolaj2023removing}.  However, compression in image formats like JPEG\footnote{\url{https://en.wikipedia.org/wiki/JPEG}} can soften high-frequency edges, hindering threshold-based detection, and introduce artifacts into the in-painted regions. FastDiME is well-suited here, as it can be used to remove shortcuts such as calipers or thicker structures and text. 

In Chapter~\ref{sec:paperB1}, \emph{we focused on fetal brain anomaly detection}. Existing methods rely on auxiliary
detection models~\cite{plotka2021fetalnet,sinclair2018human,wu2020automatic} or supervised methods~\cite{xie2020using,xie2020computer,lin2022use}, which are constrained to detecting only the most common malformations and require extensive data collection, preprocessing, and annotation. In contrast, we frame the task as an unsupervised out-of-distribution problem by leveraging a large clinical dataset of normal fetal brain images, which are more readily available than abnormal cases. We presented an inpainting-based noise-agnostic anomaly detection framework, iNAAD~\cite{olsen2024unsupervised}, that identifies anomalies using diffusion-reconstructed pseudo-normal fetal brains from multiple noise levels~\cite{graham2023denoising}. Our approach performs comparably to the supervised baseline on our challenging dataset with a wide range of fetal brain anomalies, without requiring abnormal cases during training. We also conducted the first systematic evaluation of different noise types~\cite{kascenas2023role} in DDPMs~\cite{ho2020denoising} for the fetal ultrasound setting, showing that, unlike MRI settings, where Simplex and Pyramid often prevail for anomaly detection~\cite{wyatt2022anoddpm,frotscher2023unsupervised}, Gaussian noise performs best on average for fetal ultrasound image generation, reconstruction, and anomaly detection, while Simplex noise is better at identifying highly localized fetal brain anomalies. Unlike prior studies that utilized well-curated datasets by selecting multiple planes from videos of the same patient or removing shadowed images~\cite{xie2020using,xie2020computer} -- whose reported performance should be interpreted with caution as discussed in~\cite{xie2020using} -- our dataset reflects real-world clinical challenges. The adopted inpainting strategy~\cite{lugmayr2022repaint} also avoids the extra preprocessing used in concurrent unsupervised diffusion-based pipelines~\cite{mykula2024diffusion}. Future work may fuse results across noise types and multiple images per patient, expand evaluations by anomaly subtype, and tailor the noise process to fetal ultrasound’s low signal-to-noise ratio, anisotropic patterns, and orientation dependence~\cite{asgariandehkordi2023deep}.

In Chapter~\ref{sec:paperB2}, \emph{we investigated diffusion-based counterfactual explainable AI for fetal ultrasound image quality assessment}. Unlike Chapter~\ref{sec:paperA2}, which was focused on region-constrained counterfactuals~\cite{jeanneret2023adversarial,weng2024fast,sobieski2024rethinking} to achieve minimal, localized edits, quality improvement here often requires broader modifications to the input. This is because converting a non-standard head view into a high-quality standard plane often requires reorienting the acquisition toward recommended axial planes through careful probe movements. We showed that diffusion-based methods struggle with such global changes as naively increasing classifier guidance~\cite{dhariwal2021diffusion} can introduce adversarial artifacts. To address this, we introduced Diff-ICE~\cite{pegios2024diffusion}, an iterative approach that drives toward higher-confidence counterfactuals and yields more realistic and clinically plausible transformations compared to single-iteration baselines. We validated Diff-ICE on a large fetal head dataset using fetal ultrasound–specific validity and closeness metrics that assess improvements in targeted head anatomical structures, using concept bottleneck models~\cite{lin2022saw}, and preservation of fetal identity~\cite{gabler2023fetal}. We also reported a qualitative study in which an expert preferred generated counterfactuals in most cases. Our approach allows us to visualize counterfactual paths toward higher-confidence outputs by exaggerating the target class’s semantic effect~\cite{chen2011towards,Singla2020Explanation}. This creates machine teaching~\cite{zhu2015machine,mac2018teaching} opportunities for personalized clinical education and for engaging non-experts in annotation, as suggested by related studies~\cite{goyal2019counterfactual,chiquier2025teaching}. In our informal observations, non-experts learned to distinguish standard from non-standard planes by simply reviewing the generated counterfactuals. Beyond our scope, these counterfactuals may also support synthetic data augmentation to train and improve models for fine-grained fetal head standard plane classification~\cite{maack2022gans}.

We demonstrated that Diff-ICE~\cite{pegios2024diffusion} can generate higher-quality fetal head counterfactuals for educational applications or model training. \emph{However, integration in clinical workflows will still require additional, rigorous validation.} Ideally, well-curated datasets from video scans, as used in~\cite{men2025scanahead}, that pair non-standard with corresponding standard head planes of the same fetus, would enable direct comparisons of generated versus real high-quality planes as well as evaluation of downstream effects on biometric measurements, such as fetal head circumference. Yet, any conclusions would be bound by the quality and diversity of the evaluation dataset, which can constrain the generalizability and reproducibility. In practice, the absence of ground truth data remains a central challenge for generative AI applications. To judge clinical utility, we argue that counterfactuals should be tested on target clinical tasks rather than only as data augmentation for simple benchmarks such as anatomy classification~\cite{wang2024generative}. Because fetal image quality assessment aims to secure precise measurements~\cite{salomon2019isuog}, future work could extend Diff-ICE to the abdomen and femur and assess its impact on fetal weight estimation, which relies on head circumference, abdominal circumference, and femur length, and can be directly measured after delivery~\cite{mikolaj2025predicting}. We took the first steps towards a large-scale evaluation using segmentation models for automatic caliper placement and measurements to reduce expert annotation costs. However, reliance on external models made error attribution difficult, since discrepancies could stem from the evaluation models themselves or from their behavior on generated counterfactuals. This leaves an open problem of designing simple evaluation protocols that reflect performance on downstream clinical tasks. Additional directions could include adding fetus-specific priors when multiple images per plane are available or exploring counterfactual video generation~\cite{spyrou2025causally} when video scans are available, and building real-time systems.

In Chapter~\ref{sec:chapterC}, \emph{we focused on the challenge of predicting spontaneous preterm birth from transvaginal ultrasound}. Early works were developed on small, unbalanced datasets, with limited validation of calibration and interpretability~\cite{yang2023reporting}, making them hard to reproduce.  In Chapter~\ref{sec:paperC1}, we presented the first large-scale benchmark comparing the clinical standard~\cite{salomon2019isuog} with AI baselines, including texture-based~\cite{banos2018quantitative,banos2018quantitative,fiset2019prediction,garcia2019prediction,cancino2024radiomic} and multi-task deep learning~\cite{wlodarczyk2020spontaneous} approaches. Motivated by the hypothesis that cervical texture, shape, and spatial context are strong candidates for predicting preterm births, we introduced a shape- and spatially-aware network, SA-SonoNet~\cite{pegios2023leveraging}, that fuses images with segmentations and pixel-spacing information. SA-SonoNet achieved the best performance while providing well-calibrated risk scores and enhancing explainability. In Chapter~\ref{sec:paperC2}, we provided an extensive analysis across multiple patient characteristics, hospital sites, and ultrasound machines, providing new clinical insights. Notably, SA-SonoNet performed best at earlier gestational ages, supporting more timely prophylactic intervention~\cite{sejer2025combined}. While not part of the thesis, we present an extensive bias assessment in~\cite{fournel2025cervix}. Future work could examine how presenting risk scores and saliency maps affect clinician decision-making and trust in the model~\cite{zhang2020effect}, or explore counterfactual explanations with FastDiME~\cite{weng2024fast}. 
A more holistic approach would be to implement a natural-language AI assistant~\cite{m2024augmenting} that uses LLMs~\cite{chang2024survey} to plan and orchestrate tools for risk estimation using multiple prediction models and to provide AI feedback such as segmentations and automatic measurements~\cite{wlodarczyk2019estimation,dagle2022automated,zuo2023automated,dagle2025generating,hwangbo2025ccr}, saliency maps~\cite{jeon2023comparison}, and counterfactuals, with the overall goal of supporting clinical decisions. Finally, methodological work could explore different model architectures, such as transformers~\cite{dosovitskiyimage} and emphasize multimodal fusion~\cite{xu2023multimodal}, integrating texture, shape, and spatial cervical context with patient information.

\section{Conclusion}

In this thesis, we outlined a broad agenda for explainable and generative AI in fetal ultrasound. We treated explainable AI as a practical toolkit that can help people not only understand AI model behaviour, but also recognise the strengths and limitations of AI systems, and perform data-centric and robustness analyses that can support the responsible deployment of more fair AI systems. We focused on generative counterfactual explanation methods that connect explainable and generative AI, enabling task-driven applications in fetal ultrasound. We also pushed the boundaries of the state-of-the-art for the challenging task of spontaneous preterm birth prediction from transvaginal ultrasound while enhancing explainability. Taken together, we hope this thesis inspires new research toward building AI systems that are helpful in everyday clinical practice.